\documentclass{article}
\usepackage{iclr2027_conference,times}

\usepackage{amsmath,amsfonts,bm}

\def\1{\bm{1}}

\newcommand{\pisup}[2]{#1{}^{#2}}
\newcommand{\piplus}[1]{\pisup{#1}{+}}
\newcommand{\pistar}[1]{\pisup{#1}{\star}}
\newcommand{\pirefplus}{\piplus{\pi_{\text{\normalfont ref}}}}
\newcommand{\pibetastar}{\pistar{\pi_\beta}}

\DeclareMathAlphabet{\mathsfit}{\encodingdefault}{\sfdefault}{m}{sl}
\SetMathAlphabet{\mathsfit}{bold}{\encodingdefault}{\sfdefault}{bx}{n}

\newcommand{\E}{\mathbb{E}}
\newcommand{\Ls}{\mathcal{L}}

\newcommand{\boltlabel}{\text{\normalfont \bolt{}}}
\newcommand{\ourslabel}{\text{\normalfont \ours{}}}
\newcommand{\ind}[1]{\mathbf{1}\!\left\{#1\right\}}

\newcommand{\KL}{D_{\mathrm{KL}}}

\usepackage{amsmath}
\usepackage{amssymb}
\usepackage{amsfonts}
\usepackage{amsthm}
\usepackage{algorithm}
\usepackage{algpseudocode}
\usepackage{array}
\usepackage{booktabs}
\usepackage{multirow}
\usepackage{float}
\usepackage{graphicx}
\usepackage{hyperref}
\hypersetup{hidelinks}
\usepackage[section]{placeins}
\usepackage{microtype}
\usepackage{url}
\usepackage{xcolor}
\usepackage{physics}

\graphicspath{{workspace/figures/}}

\newtheoremstyle{paperplain}
  {3pt plus 1pt minus 1pt}
  {3pt plus 1pt minus 1pt}
  {\fontfamily{LibertinusSerif-TLF}\selectfont\itshape}
  {}
  {\fontfamily{LibertinusSerif-TLF}\selectfont\bfseries}
  {.}
  {0.5em}
  {}
\theoremstyle{paperplain}
\newtheorem{theorem}{Theorem}[section]
\newtheorem{proposition}[theorem]{Proposition}
\newtheorem{lemma}[theorem]{Lemma}
\newtheorem{corollary}[theorem]{Corollary}
\theoremstyle{definition}

\newtheorem{assumption}[theorem]{Assumption}
\theoremstyle{remark}

\usepackage[capitalize,noabbrev]{cleveref}

\crefname{section}{Sec.}{Secs.}
\Crefname{section}{Sec.}{Secs.}
\crefname{subsection}{Sec.}{Secs.}
\Crefname{subsection}{Sec.}{Secs.}
\crefname{subsubsection}{Sec.}{Secs.}
\Crefname{subsubsection}{Sec.}{Secs.}
\crefname{theorem}{Thm.}{Thms.}
\Crefname{theorem}{Thm.}{Thms.}
\crefname{lemma}{Lem.}{Lems.}
\Crefname{lemma}{Lem.}{Lems.}
\crefname{proposition}{Prop.}{Props.}
\Crefname{proposition}{Prop.}{Props.}
\crefname{corollary}{Cor.}{Cors.}
\Crefname{corollary}{Cor.}{Cors.}
\crefname{definition}{Def.}{Defs.}
\Crefname{definition}{Def.}{Defs.}
\crefname{assumption}{Assump.}{Assumps.}
\Crefname{assumption}{Assump.}{Assumps.}
\crefname{remark}{Rem.}{Rems.}
\Crefname{remark}{Rem.}{Rems.}
\crefname{algorithm}{Alg.}{Algs.}
\Crefname{algorithm}{Alg.}{Algs.}
\crefname{appendix}{Appx.}{Appx.}
\Crefname{appendix}{Appx.}{Appx.}
\let\oldappendix\appendix
\renewcommand{\appendix}{
	\oldappendix
	\crefalias{section}{appendix}
	\crefalias{subsection}{appendix}
	\crefalias{subsubsection}{appendix}
}

\title{APEX: Accuracy Projection from Verifier-Labeled Experience for Offline RLVR}

\author{%
  Junbin Qiu \quad
  Menglong Zhang \quad
  Shuang Qiu \quad
  Yao Shu\thanks{Correspondence to Yao Shu \texttt{<yaoshu@hkust-gz.edu.cn>}.}%
}

\newcommand{\ours}{{\fontfamily{qpl}\selectfont APEX}}
\newcommand{\bolt}{{\fontfamily{qpl}\selectfont BOLT}}

\iclrfinalcopy
\begin{document}

\maketitle
\lhead{Preprint.}

\begin{abstract}
Reinforcement learning with verifiable rewards (RLVR) is often presented as online KL-regularized policy improvement, while practical offline pipelines cache responses and reuse verifier labels.
After logging, the learner cannot explore beyond reference support, so those labels can only justify a reference-supported policy.
Reward-weighted and rejection-sampling SFT convert verifier labels into imitation weights or filters, but they do not isolate the policy target induced by binary-verifier RLVR.
We identify that target as the accuracy-optimal reference projection, which is the zero-temperature limit of KL-regularized RLVR and, equivalently, the minimum-KL reference-supported policy with unit verifier accuracy.
This projection formulates offline RLVR as a Bernoulli density-ratio problem in which correct responses support the projected policy and incorrect responses identify reference mass to remove.
APEX (Accuracy Projection from Verifier-Labeled Experience) fits the KL reward-policy coordinate on logged reference rollouts with a binary correctness likelihood.
Our analysis establishes population policy consistency, an exact accuracy-gap identity, a finite-sample bound scaling as $1/[Nq(1-q)]$ for group size $N$ and correct-response fraction $q$, and a bias-variance explanation for weighted and rejection-sampling SFT baselines.
Ratio-stratified GSM8K studies and BigMath fine-tuning support this analysis, with the largest APEX gains occurring in rollout groups that contain both correct-response support and incorrect-response labels.
Beyond mathematical reasoning, APEX also outperforms offline baselines and online \textsc{GRPO} on Search-R1 multi-turn search and question answering.
\end{abstract}

\section{Introduction}\label{sec:introduction}

Reinforcement learning with verifiable rewards (RLVR) is a central post-training tool for reasoning models because many mathematical answers can be checked automatically.
In this setting, a verifier converts each sampled solution into a correctness label, avoiding the ambiguity of learned preference rewards for final-answer tasks.
Datasets such as GSM8K \citep{gsm8k} and BigMath \citep{bigmath} support this setting, and recent reasoning systems use correctness rewards to improve solution quality \citep{deepseekmath,grpo,tulu3}.
The standard population formulation is KL-regularized policy optimization around a reference model \citep{ziegler2019fine,stiennon2020summarize,instructgpt,dpo}.
The verifier provides an unambiguous reward signal, but the training loop remains computationally expensive.
Online PPO-style or GRPO-style RLVR follows this formulation by repeatedly sampling from the current policy, verifying responses, and updating the model \citep{ppo,deepseekmath,grpo}.
This procedure is effective, but it keeps generation, verification, and optimization coupled throughout training.

Offline RLVR decouples these stages by generating verifier-labeled responses once and reusing the logged rollouts for later optimization.
This reuse is attractive when generation or verification is expensive, and it has led to reward-weighted supervised fine-tuning, filtering, ranking, and pairwise objectives on fixed response sets \citep{dpo,bolt,var,refit,raft,rrhf,alol}.
We provide a discussion of related work on offline alignment and logged policy learning in \cref{appx:related-work}.
This reuse also changes the recoverable target.
The logging policy has already determined which completions enter the dataset, so an offline learner cannot rely on arbitrary on-policy exploration.
The recoverable policy is therefore the reference-supported policy identified by verifier labels under this support and coverage constraint.

Binary verifiable rewards make that policy explicit.
For the KL-regularized RLVR objective, every finite temperature gives a Boltzmann reweighting of the reference policy.
As the temperature goes to zero, incorrect responses receive vanishing probability, and the limit becomes the reference policy conditioned on correct completions.
This accuracy-optimal reference projection is also the minimum-KL reference-supported policy with unit verifier accuracy.
It preserves the reference model's relative preferences among correct completions while removing incorrect-response mass.
This gives offline RLVR a population target that is distinct from a generic weighted-imitation proxy (\cref{sec:prelim}).

\ours{} learns this projection through its density ratio under reference sampling.
A correct response supports the numerator of the ratio, while an incorrect response identifies reference-relative mass to reduce.
To use both signals, \ours{} writes the current policy in the reference-relative KL coordinate used by DPO and \bolt{} and fits the policy-induced score with a Bernoulli likelihood for verifier labels $r\in\{-1,+1\}$.
At the population level, the \ours{} policy risk is minimized exactly by the zero-temperature projection.
Thus $\beta$ scales the reward-policy coordinate without defining a finite-temperature weighted-SFT target.
The same density-ratio view also explains why finite rollout composition matters.
Mixed groups contain both support for the target and evidence about which reference mass the projection should remove.
All-correct groups supply correct completions but little evidence about incorrect mass, while all-incorrect groups expose a support boundary because the observed batch has no correct completion for the projection.
The mixed-correctness regime therefore provides the strongest signal for accuracy projection from verifier-labeled experience.
The algorithm is given in \cref{sec:apex-method}, and \cref{sec:accuracy-gap-ratio-efficiency} quantifies the difference between these regimes through the accuracy gap.

This perspective yields three contributions.
\textit{First}, we identify the accuracy-optimal reference projection as a principled recoverable target for offline RLVR under the KL-regularized binary-verifier objective.
\ours{} is policy-consistent for that projection, so each verifier-labeled response provides density-ratio evidence for preserving correct-response support and removing incorrect reference mass.
Its role therefore extends beyond that of a weighted demonstration (\cref{sec:prelim,sec:apex-method}).
\textit{Second}, we analyze learning from finite logged data through the accuracy gap, moving beyond heuristic filtering rules.
The exact gap identity and realizable mixed-correctness bound show that recovery improves with $Nq(1-q)$, where $N$ is group size and $q$ is the correct-response fraction, making the correct-incorrect ratio a statistical efficiency variable (\cref{sec:accuracy-gap-ratio-efficiency}).
\textit{Third}, we explain weighted and rejection-sampling SFT baselines within the same logged-rollout setting.
Finite weights leave target bias, while aggressive filtering increases weight variance when correct responses are rare.
Ratio-stratified GSM8K experiments isolate the $q(1-q)$ mechanism, and BigMath fine-tuning shows that the same accuracy-projection learner outperforms offline baselines while remaining competitive with online \textsc{GRPO} on larger math-reasoning evaluations.
Search-R1 experiments \citep{search-r1} extend the evaluation beyond mathematical reasoning to multi-turn search and question answering, where \ours{} outperforms both offline baselines and online \textsc{GRPO} on all seven QA benchmarks (\cref{sec:exp}).

\section{From KL-Regularized RLVR to Accuracy Projection}\label{sec:prelim}

Logged reference rollouts make support and coverage the first constraints in offline RLVR.
A fixed batch can only reweight outputs generated by the logging policy, so the population target must lie within reference support before a sample-level loss can be justified.
Within that support, the standard KL-regularized RLVR objective supplies the policy path, and binary-verifier evaluation selects its zero-temperature limit because pass@1 and accuracy count only correct responses.
Finite temperature then measures the residual accuracy gap, while finite logged groups determine whether the projection has observable correct-response support and incorrect-response evidence.
These objects define the density-ratio target estimated by \ours{}.

\subsection{KL-Regularized RLVR Under Reference Support}\label{sec:kl-rlvr-path}

The standard KL-regularized RLVR objective defines the reference-supported policy path.
For logged rollouts, it rewards verified correctness while penalizing movement away from $\pi_{\text{\normalfont ref}}(\cdot\mid x)$.
With prompts $x\sim\mathcal D$, binary verifier reward $r(x,y)\in\{-1,+1\}$, and temperature $\beta>0$, write the objective as
\begin{equation}\label{eq:kl-regularized-rlvr}
    \mathcal J_\beta(\pi)
    \triangleq
    \E_{x\sim\mathcal D}\!\left[
        \E_{y\sim\pi(\cdot\mid x)}\!\left[r(x,y)\right]
        -
        \beta
        \KL\!\left(
            \pi(\cdot\mid x)
            \middle\|
            \pi_{\text{\normalfont ref}}(\cdot\mid x)
        \right)
    \right].
\end{equation}
The KL penalty restricts the policy path to reference support because mass outside that support has infinite cost.
Logged-rollout training also has no samples there.
Because \cref{eq:kl-regularized-rlvr} separates over prompts, each prompt has the familiar Boltzmann reference tilt (proof in \cref{appx:proof-of-kl-rlvr-accuracy-projection-policy}).
\begin{lemma}[Finite-Temperature KL-RLVR Path]\label{lem:kl-rlvr-finite-temperature-path}
For any fixed prompt $x$ and $\beta>0$, the unique optimizer of $\max_\pi\mathcal J_\beta(\pi)$ on the reference support is
\begin{equation}\label{eq:kl-rlvr-finite-temperature-path}
    Z_\beta(x)
    \triangleq
    \E_{y'\sim\pi_{\text{\normalfont ref}}(\cdot\mid x)}\!\left[\exp(r(x,y')/\beta)\right],
    \qquad
    \pibetastar(y\mid x)
    =
    \frac{\pi_{\text{\normalfont ref}}(y\mid x)\exp(r(x,y)/\beta)}{Z_\beta(x)} .
\end{equation}
\end{lemma}

\subsection{Accuracy-Optimal Reference Projection}\label{sec:accuracy-optimal-reference-projection}

The finite-temperature tilt defines the KL path, but binary-verifier evaluation depends only on the probability assigned to correct responses.
Metrics such as pass@1 or accuracy estimate prompt-level verifier accuracy.
For stochastic labels, the posterior $\eta(x,y)\triangleq\Pr(r=1\mid x,y)$ gives the same scale through $\E[r\mid x,y]=2\eta(x,y)-1$.
In the deterministic binary setting, $\eta(x,y)=\ind{r(x,y)=1}$.
For a candidate policy $\pi$, define the correctness sets and verifier accuracies as
\begin{equation}\label{eq:accuracy-projection-objects}
    \begin{aligned}
    \mathcal Y_+(x)&\triangleq\{y:r(x,y)=1\},
    &
    \mathcal Y_-(x)&\triangleq\{y:r(x,y)=-1\},\\
    \pi^+(x)&\triangleq\pi(\mathcal Y_+(x)\mid x),
    &
    \pirefplus(x)&\triangleq\pi_{\text{\normalfont ref}}(\mathcal Y_+(x)\mid x).
    \end{aligned}
\end{equation}
With binary rewards, $\E_{y\sim\pi(\cdot\mid x)}\!\left[r(x,y)\right]=2\pi^+(x)-1$, so the reward term in \cref{eq:kl-regularized-rlvr} is verifier accuracy up to an affine scale.
The KL term controls how much reference distortion is tolerated along this accuracy path.
At finite $\beta$, every reference-supported incorrect response still receives positive probability under $\pibetastar$, contributing directly to the accuracy gap.
When verifier accuracy dominates the KL tradeoff, the reference-supported limit removes this gap while staying on the same KL path.
For $\pirefplus(x)>0$, the limit is the reference policy conditioned on correct responses, which we denote by $\pi^\star$ (proof in \cref{appx:proof-of-kl-rlvr-accuracy-projection-policy}).
\begin{theorem}[Zero-Temperature Accuracy Projection]\label{thm:zero-temperature-accuracy-projection}
For $\pirefplus(x)>0$, the finite-temperature path satisfies
\begin{equation}\label{eq:accuracy-optimal-reference-projection}
    \lim_{\beta\downarrow0}\pibetastar(y\mid x)
    =
    \pi^\star(y\mid x)
    \triangleq
    \frac{\pi_{\text{\normalfont ref}}(y\mid x)}{\pirefplus(x)}\ind{r(x,y)=1}.
\end{equation}
\end{theorem}

The zero-temperature limit removes incorrect responses while preserving reference preferences within $\mathcal Y_+(x)$.
For any two correct completions, $\pi^\star$ preserves their probability ratio under $\pi_{\text{\normalfont ref}}(\cdot\mid x)$.
Thus the accuracy-optimal reference projection is a KL projection onto unit verifier accuracy.
Equivalently, it minimizes KL divergence from the reference among reference-supported policies with unit verifier accuracy (proof in \cref{appx:proof-of-kl-rlvr-accuracy-projection-policy}), so
\begin{equation}\label{eq:minimum-kl-unit-verifier-accuracy}
    \pi^\star(\cdot\mid x)
    =
    \arg\min_{\pi\ll\pi_{\text{\normalfont ref}},\ \pi(\mathcal Y_+(x)\mid x)=1}
    \KL\!\left(\pi(\cdot\mid x)\middle\|\pi_{\text{\normalfont ref}}(\cdot\mid x)\right).
\end{equation}

\subsection{Finite Temperature Leaves an Accuracy Gap}\label{sec:finite-temperature-accuracy-gap}

The accuracy-optimal reference projection is the binary-verifier benchmark.
For any policy $\pi$, $1-\pi^+(x)$ is the prompt-level accuracy gap under \cref{eq:accuracy-projection-objects}.
Because $(\pi^\star)^+(x)=1$, the projection has zero gap.
At finite temperature, the residual gap is the incorrect-response mass under $\pibetastar$.
The finite-temperature target solves the KL-regularized objective exactly, but it can still have a large gap when correct responses are rare under the reference policy.
\begin{proposition}[Finite-Temperature Accuracy Gap]\label{prop:finite-temperature-accuracy-gap}
For any fixed prompt $x$ with $\pirefplus(x)\in(0,1)$ and any $\beta>0$, let $\pibetastar$ be the finite-temperature optimizer in \cref{lem:kl-rlvr-finite-temperature-path}.
Define $(\pibetastar)^+(x)\triangleq\pibetastar(\mathcal Y_+(x)\mid x)$ and $(\pi^\star)^+(x)\triangleq\pi^\star(\mathcal Y_+(x)\mid x)$.
Then the finite-temperature optimizer has a strictly larger accuracy gap than the accuracy-optimal reference projection:
\begin{equation}\label{eq:finite-temperature-accuracy-gap}
    1-(\pibetastar)^+(x)
    =
    \frac{1-\pirefplus(x)}
    {\pirefplus(x)e^{2/\beta}+1-\pirefplus(x)}
    >
    0
    =
    1-(\pi^\star)^+(x).
\end{equation}
\end{proposition}

The residual exposes the limitation of finite temperature.
It vanishes as $\beta\downarrow0$, but remains positive at every finite $\beta$ whenever both correct and incorrect responses have reference support.
Thus the finite-temperature KL optimizer can approximate the projection, but it cannot match its zero accuracy gap.
The same denominator compares boosted correct-response reference mass with unboosted incorrect-response mass, giving the boost needed for any target accuracy.
\begin{corollary}[Temperature Required for a Target Accuracy]\label{cor:temperature-required-for-target-accuracy}
Let $(\pibetastar)^+(x)$ be the prompt-level verifier accuracy of the finite-temperature optimizer in \cref{prop:finite-temperature-accuracy-gap}.
For any $\epsilon\in(0,1)$, $1-(\pibetastar)^+(x)\le\epsilon$ holds exactly when
\begin{equation}\label{eq:temperature-required-for-target-accuracy}
    \pirefplus(x)e^{2/\beta}
    \ge
    \frac{1-\epsilon}{\epsilon}\bigl(1-\pirefplus(x)\bigr).
\end{equation}
\end{corollary}

The temperature requirement in \cref{cor:temperature-required-for-target-accuracy} depends on the correct-incorrect mass ratio, so a temperature choice alone does not guarantee verifier accuracy.
If $\pirefplus(x)e^{2/\beta}\le1-\pirefplus(x)$, the exponential target still assigns at least half its mass to incorrect responses, so its binary-verifier value remains poor despite exact finite-temperature optimality.
\Cref{cor:temperature-required-for-target-accuracy} equivalently requires $e^{2/\beta}\ge(1-\pirefplus(x))(1-\epsilon)/[\pirefplus(x)\epsilon]$, so driving the gap below $\epsilon$ for small $\pirefplus(x)$ requires an exponential correct-incorrect ratio of order $1/[\pirefplus(x)\epsilon]$.
A larger ratio reduces target bias in $1-\pi^+$, but concentrates empirical fitting on rare correct responses.
This is the finite-temperature weighted-SFT tradeoff analyzed in \cref{prop:weighted-sft-bias-variance}.
Correct-only rejection sampling is the infinite-ratio limit. It removes the population accuracy gap, but applying it to finite logged rollouts discards the incorrect-response labels that identify which logged mass to remove.
The binary-verifier metric therefore changes the learning problem by specifying the zero-temperature projection as the target.
Recovering that policy from logged data depends on the available correctness evidence.

\subsection{Support and Evidence in Logged Rollouts}\label{sec:fixed-rollout-evidence-boundary}

The accuracy-projection target fixes the population policy, while logged rollouts impose the support and coverage constraints of offline training.
The projection only reweights correct completions within reference support.
It preserves relative mass inside $\mathcal Y_+(x)$ and creates no mass outside the logging policy's support.
If $\pirefplus(x)=0$, no reference-supported policy can realize $\pi^\star$.
A finite logged group imposes an additional sampling constraint because it may contain no correct response even when $\pirefplus(x)>0$.
Such an all-incorrect group reflects a limitation of offline support and does not establish that no correct completion exists.
Its labels identify incorrect responses to suppress, but provide no correct completion whose reference-relative mass can estimate the projection numerator.
This boundary is reflected in the accuracy-projection density ratio. Its numerator is estimable only from observed correct responses, while zeros on incorrect responses directly lower reference-relative mass.

\section{\ours{}: Accuracy Projection from Verifier-Labeled Experience}\label{sec:apex-method}\label{sec:fixed-rollout-problems}

With logged support fixed, a verifier label trains the policy in the KL reward-policy coordinate used by DPO and \bolt{} \citep{dpo,bolt}.
For the finite-temperature optimizer in \cref{lem:kl-rlvr-finite-temperature-path}, rearranging the Boltzmann form writes the reward, up to a prompt-only shift, as $\beta\log(\pibetastar(y\mid x)/\pi_{\text{\normalfont ref}}(y\mid x))+\beta\log Z_\beta(x)$.
This coordinate treats the policy/reference log ratio as a policy-implied reward estimate.
\ours{} retains this coordinate but changes the observation model because a binary verifier reveals correctness and does not provide a calibrated finite-temperature reward value.

The accuracy-optimal reference projection determines the roles of correct and incorrect labels in density-ratio estimation.
Under reference sampling, target matching is a density-ratio problem \citep{bolt}.
For the projection, the ratio is
\begin{equation}\label{eq:accuracy-projection-density-ratio}
    \rho^\star_{\text{\normalfont acc}}(y\mid x)
    \triangleq
    \frac{\pi^\star(y\mid x)}{\pi_{\text{\normalfont ref}}(y\mid x)}
    =
    \frac{\ind{r(x,y)=1}}{\pirefplus(x)} .
\end{equation}
This ratio turns each verifier label into a sample-level density-ratio signal.
A correct response estimates the numerator and keeps reference-relative mass, scaled only by the prompt-level reference-accuracy normalizer.
An incorrect response has zero target density, so it directly decreases reference-relative mass and is not used as a low-weight demonstration.

To make this signal trainable, \ours{} uses the current policy as an implicit reward estimator in the coordinate used by DPO and \bolt{}.
The sampled normalizer $\hat Z(x)$ is the logged-rollout analogue of $Z_\beta(x)$ in the optimal-policy identity, and substituting $\pi_\theta$ for the unknown optimizer gives
\begin{equation}\label{eq:apex-score}
    f_\theta(x,y)
    =
    \beta\log\frac{\pi_\theta(y\mid x)}{\pi_{\text{\normalfont ref}}(y\mid x)}
    +
    \beta\log\hat Z(x).
\end{equation}
Here $\hat Z(x)=N^{-1}\sum_{i=1}^N\exp(r_i/\beta)$ is computed once from the logged reference group.
Because $\hat Z(x)$ is prompt-only, it estimates the KL-coordinate intercept while leaving normalized within-prompt policy ratios unchanged.
The response-dependent part of $f_\theta$ is the current policy's reference-relative log density ratio, scaled by $\beta$.
Thus $f_\theta$ is the reward-scale estimate implied by the KL optimal-policy identity, not an arbitrary classifier score.

The projection ratio then determines how to fit this reward estimate.
A verifier label $r\in\{-1,+1\}$ supplies the correct-versus-incorrect class, and we use the policy-implied reward as the Bernoulli logit in
\begin{equation}\label{eq:apex-logistic-loss}
    \ell_{\ourslabel}(r,f)=\log\!\left(1+\exp[-r f]\right).
\end{equation}
This loss is the negative log-likelihood for classifying verifier-correct responses in the KL reward coordinate.
Its Bayes logit is the posterior log-odds, and proper composite losses such as logistic loss are a standard approach to density-ratio estimation by classification \citep{gutmann2010nce,reid2010composite,nguyen2010estimating,menon2016linking}.
Correct responses raise the implied reward and reference-relative density, while incorrect responses lower them. The Bernoulli likelihood keeps each sample update bounded.

\Cref{alg:apex} carries out this density-ratio update as a two-stage offline procedure.
The generation stage fixes the evidence set by sampling from $\pi_{\text{\normalfont ref}}(\cdot\mid x)$, computing verifier rewards, estimating $\hat Z(x)$, and storing $(x,y_i,r_i,\hat Z(x))$.
The optimization stage evaluates \cref{eq:apex-score}, fits \cref{eq:apex-logistic-loss}, and updates only $\pi_\theta$.
Rollouts fix the support, and learning changes only the reference-relative density assigned to cached responses.

\begin{algorithm}[H]
\caption{\ours{}: Accuracy Projection from Verifier-Labeled Experience}
\label{alg:apex}
\small
\begin{algorithmic}
\Require Prompts $\mathcal X_{\text{\normalfont train}}$, reference policy $\pi_{\text{\normalfont ref}}$, verifier $r(x,y)\in\{-1,+1\}$, rollout size $N$, minibatch size $B$, steps $T$, temperature $\beta$, step size $\alpha_{\text{\normalfont step}}$.
\Ensure Optimized policy $\pi_\theta$.
\end{algorithmic}
\begin{minipage}[t]{0.5\linewidth}
\begin{algorithmic}[1]
\Statex \textbf{Stage I: Reference rollout construction}
\State Initialize rollout dataset $\mathcal R\gets\emptyset$.
\For{$x\in\mathcal X_{\text{\normalfont train}}$}
    \State Sample $\{y_i\}_{i=1}^{N}\sim\pi_{\text{\normalfont ref}}(\cdot\mid x)$.
    \State Evaluate $r_i\gets r(x,y_i)$ for $i=1,\ldots,N$.
    \State Estimate $\hat Z(x)\gets N^{-1}\sum_{i=1}^{N}\exp(r_i/\beta)$.
    \State Store $\mathcal R\gets\mathcal R\cup\{(x,y_i,r_i,\hat Z(x))\}_{i=1}^{N}$.
\EndFor
\algstore{apexstage}
\end{algorithmic}
\end{minipage}\hfill
\begin{minipage}[t]{0.55\linewidth}
\begin{algorithmic}[1]
\algrestore{apexstage}
\Statex \textbf{Stage II: Accuracy-projection optimization}
\State Initialize $\pi_\theta\gets\pi_{\text{\normalfont ref}}$.
\For{$t=1,\ldots,T$}
    \State Sample $\mathcal B_t=\{(x_j,y_j,r_j,\hat Z(x_j))\}_{j=1}^{B}\subset\mathcal R$.
    \State Compute $f_j\gets f_\theta(x_j,y_j)$ using \cref{eq:apex-score}.
    \State Set $\widehat{\mathcal L}_{\ourslabel}\gets B^{-1}\sum_{j=1}^{B}\ell_{\ourslabel}(r_j,f_j)$.
    \State Take one optimizer step with $\nabla_\theta \widehat{\mathcal L}_{\ourslabel}$ and $\alpha_{\text{\normalfont step}}$.
\EndFor
\State \Return $\pi_\theta$.
\end{algorithmic}
\end{minipage}
\end{algorithm}

\FloatBarrier

\section{Accuracy-Gap Bounds and Ratio Efficiency}\label{sec:accuracy-gap-ratio-efficiency}

The accuracy-projection density ratio fixes the target, while \cref{alg:apex} estimates it through the binary correctness likelihood.
A classifier loss alone establishes label predictability, but the policy claim requires more.
After the learned score is normalized into a policy, the relevant guarantee is that the induced policy matches the accuracy-optimal reference projection, not a finite-temperature imitation target.
Policy consistency establishes this population link and leaves finite logged data as the remaining error source.
\begin{theorem}[\ours{} Policy Consistency]\label{thm:apex-policy-consistency}
For any prompt $x$ with $\pirefplus(x)>0$, suppose $\theta$ is a population minimizer of the prompt-conditioned \ours{} loss obtained by averaging \cref{eq:apex-logistic-loss} over reference rollouts.
Then
\begin{equation}\label{eq:apex-policy-consistency}
    \pi_\theta(\cdot\mid x)=\pi^\star(\cdot\mid x).
\end{equation}
\end{theorem}

Policy consistency gives the classifier-based update its policy meaning (proof in \cref{appx:proof-of-apex-optimal-target}).
The learned score matters through the policy it normalizes into, and that policy is the KL path's zero-temperature endpoint.
After prompt-only normalizers cancel in $\pi_\theta$, the population minimizer removes density from $\mathcal Y_-(x)$ and preserves the reference distribution inside $\mathcal Y_+(x)$.
This separates two roles that weighted-SFT objectives tend to conflate.
The parameter $\beta$ scales the reward-policy coordinate and bounds updates, while the normalized target remains the accuracy-optimal projection.
A remaining performance gap therefore reflects finite-data error in recovering the projection from logged correctness evidence and does not indicate a different population target.
The accuracy-gap identity measures that error on the same verifier-accuracy scale used in evaluation.

\begin{theorem}[Accuracy-Gap Identity]\label{thm:accuracy-gap-identity}
For any prompt $x$ with $\pirefplus(x)>0$ and any \ours{} policy $\pi_\theta\ll\pi_{\text{\normalfont ref}}$, the accuracy gap under the binary verifier is exactly the reference-weighted density ratio that remains on incorrect responses:
\begin{equation}\label{eq:accuracy-gap-identity}
    1-\piplus{\pi_\theta}(x)
    =
    \E_{y\sim\pi_{\text{\normalfont ref}}(\cdot\mid x)}
    \!\left[
    \frac{\pi_\theta(y\mid x)}{\pi_{\text{\normalfont ref}}(y\mid x)}
    \ind{r(x,y)=-1}
    \right].
\end{equation}
\end{theorem}

The identity turns the accuracy gap into measurable policy mass (proof in \cref{appx:proof-of-apex-finite-sample-accuracy-gap}).
Since $(\pi^\star)^+(x)=1$, every remaining error is reference-relative density left on $\mathcal Y_-(x)$.
Incorrect rollouts therefore identify the exact mass that prevents the learned policy from matching the projection, giving them a role beyond that of discarded demonstrations.
This identity places pass@1-style evaluation on the same scale as the density-ratio learner.
Improving verifier accuracy requires reducing reference-relative density on incorrect completions, so increasing likelihood on known correct ones is not the only consideration.
All-correct logged groups can imitate numerator support but cannot reveal which incorrect mass remains, while all-incorrect groups reveal mass to suppress but provide no correct anchor for the projected policy.
Finite-sample recovery therefore depends on the amount of contrast in the logged group.
\begin{theorem}[\ours{} Mixed-Correctness Accuracy-Gap Bound]\label{thm:apex-mixed-correctness-accuracy-gap}
For any retained prompt group of size $N$ with $k(x)$ correct responses and correct-response fraction $q=k(x)/N\in(0,1)$, assume the score class contains an accuracy-projection score whose induced policy is $\pi^\star$.
Equivalently, this score represents the accuracy-projection density ratio up to a prompt-only shift.
Assume also the standard local fast-rate and calibrated-surrogate conditions in \cref{appx:proof-of-apex-finite-sample-accuracy-gap}.
If $\hat\theta$ exactly minimizes the empirical \ours{} loss over a bounded accuracy-projection score class with effective dimension $d_{\text{\normalfont eff}}$, then, with probability at least $1-\delta$,
\begin{equation}\label{eq:apex-mixed-correctness-accuracy-gap}
    1-\piplus{\pi_{\hat\theta}}(x)
    \lesssim
    \frac{d_{\text{\normalfont eff}}+\log(1/\delta)}{Nq(1-q)}.
\end{equation}
\end{theorem}

The bound describes finite-data recovery in terms of the same accuracy gap.
Under realizability and exact empirical optimization, there is no misspecification or optimization residual.
The main statistical limitation is therefore explicit, with the remaining gap to $\pi^\star$ bounded at order $1/[Nq(1-q)]$.
The term has the form of a case-control efficiency factor because accuracy projection needs both sides of the binary verifier label.
Correct responses estimate the numerator of the projected density ratio, while incorrect responses estimate the denominator-side mass removed from the learned policy.
If $q$ is near one, the batch contains many examples to imitate but little contrast for suppressing incorrect completions.
If $q$ is near zero, the batch contains many failures but too little correct-response support to anchor the projected policy.
This bound identifies mixed-correctness groups as the most informative regime and distinguishes the failure modes of the two boundary groups in ratio-stratified experiments.
The controlled study in \cref{appx:exp-accuracy-gap,fig:accuracy-gap-study} shows smaller accuracy gaps near balanced allocations $q=0.5$ and decreasing gaps as the sample size $N$ increases, consistent with the statistical efficiency mechanism captured by $Nq(1-q)$.
\begin{corollary}[Correctness-Ratio Efficiency]\label{cor:apex-ratio-efficiency}
Let $q$ be the retained correct-response fraction in \cref{thm:apex-mixed-correctness-accuracy-gap}.
For fixed $N$, $d_{\text{\normalfont eff}}$, and $\delta$, a balanced mixed-correctness group minimizes the upper bound in \cref{thm:apex-mixed-correctness-accuracy-gap}, giving
\begin{equation}\label{eq:apex-ratio-efficiency}
    \arg\min_{q\in(0,1)}
    \frac{d_{\text{\normalfont eff}}+\log(1/\delta)}{Nq(1-q)}
    =
    \frac12 .
\end{equation}
\end{corollary}

Minimizing the leading term converts the bound into the ratio rule (proof in \cref{appx:proof-of-apex-finite-sample-accuracy-gap}).
The factor $q(1-q)$ measures the correctness contrast present in a retained rollout group.
Either boundary is inefficient because $q\approx1$ loses incorrect-response labels, while $q\approx0$ loses correct-response support.
The leading term is minimized by a balanced mixed-correctness group, providing a direct empirical test of the theory.
\Cref{fig:accuracy-gap-study} in \cref{appx:exp-accuracy-gap} provides a controlled empirical view of this ratio rule.
Holding the sample size $N$ fixed, the measured incorrect-response mass follows a U-shaped profile across $q$, with smaller gaps under balanced allocations and an empirical minimum near $q=1/2$.
In finite training, performance need not peak exactly at $q=1/2$.
When correct completions are scarce or model capacity is limited, preserving more correct-response support can shift the empirical optimum toward correct-rich groups.
The more general implication is that changing the retained correct-incorrect ratio should affect \ours{} through the accuracy-projection contrast term, while weighted or rejection-sampling SFT follows its own bias-variance curve.
Finite correctness weights leave accuracy-gap bias, while correct-only filtering removes that bias at the cost of $1/q$-type variance (formal statement in \cref{prop:weighted-sft-bias-variance}).
The empirical evaluation examines these two implications separately. Ratio-stratified GSM8K splits isolate the $q(1-q)$ mechanism, and BigMath fine-tuning tests whether respecting the logged-support boundary improves larger offline RLVR runs.

\section{Experiments: Correctness Labels in Logged Rollouts}\label{sec:exp}

The accuracy-gap bound yields a testable prediction for offline RLVR with verifier-labeled rollouts.
If \ours{} learns the accuracy-optimal reference projection, its advantage depends on two kinds of evidence in each logged group.
Correct responses support the projection numerator, and incorrect responses identify reference mass to remove.
\Cref{thm:apex-mixed-correctness-accuracy-gap} therefore predicts the clearest separation in mixed-correctness groups, and \cref{cor:apex-ratio-efficiency} identifies $q=1/2$ as the optimum of the leading bound.
Weighted and rejection-sampling SFT baselines follow a different curve because they continue to treat retained responses as demonstrations, incurring either finite-temperature target bias or high variance on rare correct samples (formalized in \cref{prop:weighted-sft-bias-variance}).
The main experiments consist of a ratio-stratified GSM8K study, a BigMath fine-tuning study, and a Search-R1 agentic study.
The GSM8K study fixes the backbone, verifier, group size, and correctness composition (\cref{sec:exp-ratio-stratified}).
The BigMath study uses the natural rollout composition and evaluates whether the same logged-support rule improves larger offline RLVR runs compared with offline weighted-SFT baselines and online \textsc{GRPO} (\cref{sec:exp-large-scale}).
The Search-R1 study extends the evaluation beyond mathematical reasoning to multi-turn search and question answering (\cref{sec:exp-search-r1}).

\subsection{Ratio-Stratified GSM8K Study}\label{sec:exp-ratio-stratified}

The GSM8K study varies the correct-response fraction $q$ in \cref{eq:apex-mixed-correctness-accuracy-gap}.
The study uses \texttt{Qwen2.5-Math-1.5B} on GSM8K \citep{gsm8k}, which contains $7473$ training problems, and samples $N=8$ responses per prompt from the fixed reference policy.
Prompt-group rejection sampling retains only groups with a prescribed empirical incorrect-response fraction, thereby changing $q$ while keeping the backbone, verifier, group size, and rollout policy fixed.
The comparison includes \ours{}, \bolt{} \citep{bolt}, VAR \citep{var}, ReFit \citep{refit}, and PMPO \citep{pmpo}, all trained on the same reference-policy rollouts.
This ratio stratification examines the mixed-correctness regime highlighted by the finite-sample bound, while all-correct and all-incorrect boundary groups reveal which part of the logged evidence is missing.
More setup details are in \cref{appx:exp-setup}.

\begin{figure}[H]
    \centering
    \includegraphics[width=1.0\textwidth]{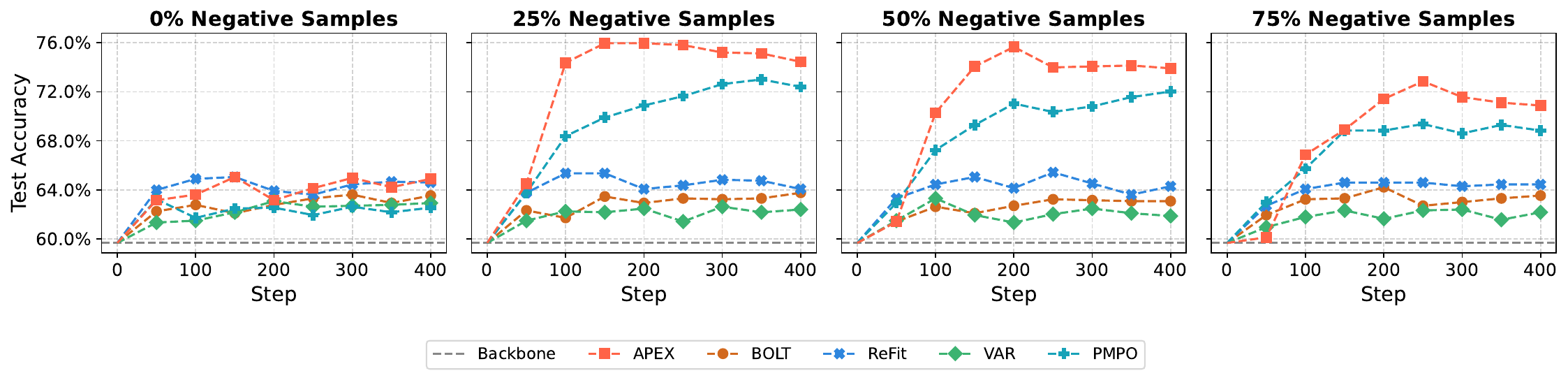}
    \caption{Ratio-stratified GSM8K rollouts show the effect of mixed correctness.
    Each panel reports test accuracy during training for retained prompt groups with the shown incorrect-response fraction, so $q$ is the complementary correct-response fraction.
    All methods use the same reference-policy rollouts, and the dashed horizontal line is the \texttt{Qwen2.5-Math-1.5B} backbone.}
    \label{fig:gsm8k-neg-ratio}
\end{figure}

The curves in \cref{fig:gsm8k-neg-ratio} show the largest \ours{} gains in the mixed-correctness regime.
With $25\%$, $50\%$, and $75\%$ incorrect responses, \ours{} achieves the highest accuracies at approximately $76.0\%$, $75.7\%$, and $72.9\%$, exceeding \bolt{}, VAR, ReFit, and PMPO in each split.
These gains match the finite-sample scaling in \cref{thm:apex-mixed-correctness-accuracy-gap}, with retained groups being most useful when correct-response support and incorrect-response labels are both present.
The best stratified result occurs at the correct-rich $25\%$-incorrect split, not the idealized $50\%$ split.
This suggests that correct-response support is the more limited resource in this finite-data experiment.
The boundary groups further support this interpretation.
With only correct responses, all methods improve over the backbone and the \ours{} advantage is modest because no incorrect labels identify reference mass to remove.
With only incorrect responses, \ours{} and PMPO collapse sharply, and \bolt{}, ReFit, and VAR also fail to improve meaningfully.
This collapse reflects an offline support boundary and does not imply that the prompts are intrinsically unsolvable.
The logged group contains no correct-response anchor for $\pi^\star$, and \cref{appx:exp-all-incorrect} examines this failure mode directly.
The GSM8K study therefore supports both parts of the claim about correctness evidence.
Mixed groups show the $Nq(1-q)$ efficiency advantage, while boundary groups show the limits of recovering the projection from logged rollouts.

\subsection{BigMath Offline Fine-Tuning}\label{sec:exp-large-scale}

Following the ratio-stratified study, the BigMath experiment tests whether the same evidence rule applies to naturally occurring rollout compositions without prescribing the ratio.
The large-scale study uses \texttt{Qwen2.5-Math-7B} and \texttt{Qwen3-8B} as base models.
For $50$k BigMath training problems \citep{bigmath}, the fixed reference policy samples $N=8$ responses per problem.
Because all-incorrect groups contain no logged correct-response support for the projection numerator, training removes them and fine-tunes on the remaining data.
Within each backbone, all offline methods use the same retained rollouts and verifier labels, so the comparison isolates the optimization objective from the data-retention rule.
As in \cref{sec:exp-ratio-stratified}, the offline baselines are \bolt{}, ReFit \citep{refit}, VAR \citep{var}, and PMPO \citep{pmpo}. 
Group-Relative Policy Optimization (\textsc{GRPO} \citep{grpo}) serves as the online baseline.
Evaluation uses six math reasoning benchmarks, including MATH-500 \citep{math}, Minerva \citep{minerva}, Olympiad benchmarks \citep{olympiadbench}, and AIME 2024--2026 \citep{aime24,aime25,aime26}.
This transfer setting evaluates whether the accuracy-projection objective remains useful once the finite-support boundary is respected in larger offline fine-tuning.
Experimental details are in \cref{appx:exp-setup}.

\begin{table}[H]
\centering
\caption{\textbf{BigMath fine-tuning results.}
\ours{} improves offline fine-tuning across math reasoning benchmarks.
For AIME 24, 25, and 26, we report average accuracy over $32$ responses per problem, while the other benchmarks use one response per problem.
Parenthesized values are absolute percentage-point gains over the backbone in the same model block.
The best scores are shown in bold, and the second-best scores are underlined.}
\label{tab:bigmath-accuracy}
\footnotesize
\setlength{\tabcolsep}{3.2pt}
\renewcommand{\arraystretch}{1.02}
\definecolor{TableGainRed}{RGB}{150,0,0}
\newcommand{\accgain}[1]{\textcolor{TableGainRed}{\scriptsize (#1)}}
\begin{tabular}{@{}clccccccc@{}}
\toprule
\multirow{2}{*}{\textbf{Model}}
& \multirow{2}{*}{\textbf{Method}}
& \multicolumn{3}{c}{\textbf{Mathematical Reasoning}}
& \multicolumn{3}{c}{\textbf{AIME avg@32}}
& \textbf{Summary} \\
\cmidrule(lr){3-5}\cmidrule(lr){6-8}\cmidrule(lr){9-9}
& & \textbf{MATH-500} & \textbf{Minerva} & \textbf{Olympiad} & \textbf{AIME 24} & \textbf{AIME 25} & \textbf{AIME 26} & \textbf{Avg.} \\
\midrule
\multirow{7}{*}{\shortstack{Qwen2.5\\-Math-7B}}
& Backbone & 57.2 & 18.4 & 25.8 & 7.4 & 2.5 & 2.4 & 19.0 \\
& GRPO & \textbf{62.6} \accgain{+5.4} & 20.6 \accgain{+2.2} & \underline{32.0} \accgain{+6.2} & 13.1 \accgain{+5.7} & \underline{5.9} \accgain{+3.4} & \underline{6.5} \accgain{+4.1} & \underline{23.5} \accgain{+4.5} \\
& \bolt{} & 59.6 \accgain{+2.4} & 20.2 \accgain{+1.8} & 28.8 \accgain{+3.0} & 11.7 \accgain{+4.3} & 4.4 \accgain{+1.9} & 5.3 \accgain{+2.9} & 21.7 \accgain{+2.7} \\
& VAR & 61.4 \accgain{+4.2} & 20.2 \accgain{+1.8} & 28.8 \accgain{+3.0} & 12.4 \accgain{+5.0} & 5.5 \accgain{+3.0} & 5.9 \accgain{+3.5} & 22.4 \accgain{+3.4} \\
& ReFit & 59.4 \accgain{+2.2} & 19.5 \accgain{+1.1} & 28.6 \accgain{+2.8} & \underline{13.8} \accgain{+6.4} & 4.9 \accgain{+2.4} & 6.2 \accgain{+3.9} & 22.1 \accgain{+3.1} \\
& PMPO & \textbf{62.6} \accgain{+5.4} & \underline{21.0} \accgain{+2.6} & 31.6 \accgain{+5.8} & 11.1 \accgain{+3.8} & 4.3 \accgain{+1.8} & 4.1 \accgain{+1.7} & 22.5 \accgain{+3.5} \\
& \ours{} & \underline{62.4} \accgain{+5.2} & \textbf{22.1} \accgain{+3.7} & \textbf{32.8} \accgain{+7.0} & \textbf{14.3} \accgain{+6.9} & \textbf{7.2} \accgain{+4.7} & \textbf{6.8} \accgain{+4.4} & \textbf{24.3} \accgain{+5.3} \\
\midrule
\multirow{7}{*}{\shortstack{Qwen3-8B}}
& Backbone & 70.0 & 31.6 & 39.6 & 8.3 & 5.2 & 4.9 & 26.6 \\
& GRPO & 77.6 \accgain{+7.6} & \underline{40.8} \accgain{+9.2} & \textbf{45.5} \accgain{+5.9} & 11.5 \accgain{+3.1} & 10.4 \accgain{+5.2} & \underline{7.5} \accgain{+2.6} & \underline{32.2} \accgain{+5.6} \\
& \bolt{} & 71.6 \accgain{+1.6} & 34.6 \accgain{+2.9} & 42.7 \accgain{+3.1} & \underline{11.6} \accgain{+3.2} & 9.7 \accgain{+4.5} & 7.1 \accgain{+2.2} & 29.6 \accgain{+3.0} \\
& VAR & 71.2 \accgain{+1.2} & 33.8 \accgain{+2.2} & \underline{43.5} \accgain{+3.9} & 10.5 \accgain{+2.2} & \underline{10.8} \accgain{+5.6} & 6.6 \accgain{+1.7} & 29.4 \accgain{+2.8} \\
& ReFit & 72.6 \accgain{+2.6} & 33.5 \accgain{+1.8} & 42.7 \accgain{+3.1} & 11.2 \accgain{+2.9} & 9.6 \accgain{+4.4} & 7.2 \accgain{+2.3} & 29.5 \accgain{+2.9} \\
& PMPO & \textbf{78.8} \accgain{+8.8} & 40.1 \accgain{+8.5} & \textbf{45.5} \accgain{+5.9} & 11.2 \accgain{+2.9} & 9.7 \accgain{+4.5} & \underline{7.5} \accgain{+2.6} & 32.1 \accgain{+5.5} \\
& \ours{} & \underline{78.6} \accgain{+8.6} & \textbf{41.5} \accgain{+9.9} & \textbf{45.5} \accgain{+5.9} & \textbf{12.8} \accgain{+4.5} & \textbf{11.8} \accgain{+6.6} & \textbf{7.8} \accgain{+2.9} & \textbf{33.0} \accgain{+6.4} \\
\bottomrule
\end{tabular}
\end{table}

The BigMath results in \cref{tab:bigmath-accuracy} extend the ratio evidence to larger offline fine-tuning.
On \texttt{Qwen2.5-Math-7B}, \ours{} increases the average score from $19.0\%$ to $24.3\%$, a $+5.3$-point gain over the backbone and a $+1.8$-point gain over the strongest offline baseline.
It also achieves the best scores on Minerva, Olympiad, and all three AIME evaluations, while staying within $0.2$ percentage points of online \textsc{GRPO} on MATH-500.
On \texttt{Qwen3-8B}, \ours{} reaches the highest average score of $33.0\%$, compared with $26.6\%$ for the backbone, $32.2\%$ for \textsc{GRPO}, and $32.1\%$ for PMPO.
Because every offline method trains on the same retained rollouts, these gains point to differences in the learning signal and cannot be attributed to a data advantage.
These results are consistent with the ratio-efficiency mechanism, under which accuracy-projection learning is most useful when sampled groups contain many incorrect responses but still retain enough correct responses to support the target policy.
The BigMath gains do not come from a measurable loss of general language ability.
\Cref{appx:exp-catastrophic-forgetting} shows that \ours{} remains comparable to the offline baselines on PIQA, HellaSwag, WinoGrande, and RACE after math fine-tuning.

\subsection{Search Agentic Reinforcement Learning}\label{sec:exp-search-r1}

We extend the evaluation beyond mathematical reasoning to Search-R1 \citep{search-r1}, where a language model interleaves reasoning with search-tool calls that retrieve observations before producing a final answer.
Starting from \texttt{Qwen2.5-3B-Instruct}, we train \ours{}, \bolt{}, VAR, ReFit, and PMPO on the same logged trajectories from Natural Questions (NQ) and HotpotQA \citep{nq,hotpotqa}, with correctness labels determined by the final answer.
\textsc{GRPO} serves as an online reference.
Evaluation covers held-out NQ and HotpotQA questions and five additional QA datasets to assess transfer.
Training and evaluation settings are given in \cref{tab:exp-hparams-search-r1}.

\begin{table}[htbp]
    \centering
    \caption{Accuracy evaluation for the Search-R1 task on \texttt{Qwen2.5-3B-Instruct}.
    Bold denotes the best score among offline methods in each column.}
    \label{tab:search-r1-main}
    \small
    \renewcommand{\arraystretch}{1.08}
    \begin{tabular}{@{}lrrrrrrrr@{}}
        \toprule
        Method & NQ & TriviaQA & PopQA & HotpotQA & 2Wiki & MuSiQue & Bamboogle & Avg. \\
        \midrule
        Backbone & 20.89 & 44.64 & 28.39 & 20.16 & 20.52 & 5.01 & 16.13 & 22.25 \\
        GRPO & 34.82 & 56.25 & 38.14 & 30.43 & 30.08 & 8.65 & 21.77 & 31.45 \\
        \midrule
        \bolt{} & 24.71 & 47.53 & 31.42 & 22.44 & 22.19 & 5.05 & 21.60 & 24.99 \\
        VAR & 22.58 & 45.11 & 30.06 & 19.96 & 20.86 & 5.21 & 18.40 & 23.17 \\
        ReFit & 30.06 & 50.10 & 33.67 & 24.88 & 25.67 & 5.79 & 18.40 & 26.94 \\
        PMPO & 33.10 & 51.94 & 35.93 & 26.85 & 24.96 & 6.79 & 19.20 & 28.39 \\
        \ours{} & \textbf{38.17} & \textbf{57.09} & \textbf{40.25} & \textbf{32.68} & \textbf{33.25} & \textbf{9.72} & \textbf{24.80} & \textbf{33.71} \\
        \bottomrule
    \end{tabular}%
\end{table}

In \cref{tab:search-r1-main}, \ours{} reaches $33.71\%$ average accuracy, compared with $28.39\%$ for PMPO, the strongest offline baseline, a gain of $5.32$ percentage points.
It outperforms all four offline baselines on every benchmark and exceeds the online \textsc{GRPO} reference by $2.26$ percentage points on average.
These gains indicate that verifier-labeled trajectories remain effective for learning search policies from fixed offline data.

\section{Conclusion}

Offline RLVR involves more than implementing online RLVR at a lower cost.
After rollouts are logged, the relevant policy is the accuracy-optimal reference projection supported by those rollouts.
That policy is the zero-temperature limit of KL-regularized RLVR, and \ours{} is policy-consistent for it.
With finite logged data, the accuracy gap decreases with $Nq(1-q)$, mixed-correctness groups supply the contrast needed for density-ratio estimation, and weighted or rejection-sampling SFT trades finite-temperature target bias against high weight variance.
Empirically, ratio-stratified GSM8K rollouts show the mixed-correctness advantage and a correct-rich finite-data optimum, while BigMath fine-tuning shows transfer to larger offline RLVR runs.
Search-R1 results extend these gains beyond mathematical reasoning to multi-turn search and question answering.
The method remains restricted to fixed reference support.
All-incorrect logged groups indicate that the observed batches lack correct-response support, not that a prompt is unsolvable.

\bibliographystyle{iclr2027_conference}
\bibliography{workspace/references}

\clearpage
\appendix
\section{Related Work}\label{appx:related-work}

\textbf{Online RLHF and RLVR.}
RLHF optimizes learned rewards with a KL penalty to a reference model, while DPO exposes the associated policy identity through reference-relative classification \citep{ziegler2019fine,stiennon2020summarize,instructgpt,dpo}.
RLVR systems apply correctness rewards in PPO- or GRPO-style online loops \citep{deepseekmath,tulu3,grpo}.
In contrast, fixed reference rollouts constrain the recoverable policy at logging time; under binary verifiers, we study the zero-temperature accuracy projection on that support rather than a generic weighted-imitation distribution.

\textbf{Offline alignment from fixed responses.}
\bolt{} fits a finite-temperature Boltzmann target, VAR and ReFit use reward-weighted fine-tuning, and RAFT, RRHF, and A-LoL use selection, ranking, or sequence-level advantages \citep{bolt,var,refit,raft,rrhf,alol}.
Whereas these methods use failures as low-weight, rejected, or ranking examples, \ours{} treats them as evidence about reference mass to remove; correct samples support the projection numerator, making mixed-correctness groups especially informative.

\textbf{Logged policy learning and density-ratio estimation.}
Logged bandit and offline-RL theory emphasizes behavior-policy support, coverage, and conservative control of out-of-distribution actions \citep{swaminathan2015counterfactual,bcq,levine2020offline,cql,iql,zhao2025fdivergence}.
With the language-model reference as the known behavior policy, \ours{} targets verifier accuracy without value-function learning.
Classifier-based density-ratio estimation and proper composite losses motivate fitting reference-relative odds with a logistic likelihood \citep{gutmann2010nce,reid2010composite,bartlett2006convexity,nguyen2010estimating,menon2016linking}.
Unlike work on mathematical reasoning benchmarks, verifiable data, or process supervision \citep{gsm8k,bigmath,processoutcome,letsverify}, we treat verifier labels as given and study the reference-supported policy update they identify.

\section{Proofs and Technical Details}\label{appx:proofs}

Accuracy projection links the KL-regularized RLVR path, the \ours{} loss, and the observed ratio effects.
The deferred derivations below make that link explicit.
The first part derives the finite-temperature KL path and its zero-temperature accuracy projection.
The second part proves that the Bernoulli reference-relative learner is policy-consistent for that projection and that finite mixed-correctness groups control the remaining accuracy gap.
The remaining arguments address the weighted-SFT bias-variance comparison, the logged-support boundary, local update directions, and the finite-step optimization residuals that are not included in the main theorem's stated bound.

\subsection{Accuracy Projection Along the KL-RLVR Path}\label{appx:proof-of-kl-rlvr-accuracy-projection-policy}
\begin{proof}[Proof of \cref{lem:kl-rlvr-finite-temperature-path}]
Fix a prompt $x$ and write
\begin{equation}
    Z_\beta(x)=\E_{y'\sim\pi_{\text{\normalfont ref}}(\cdot\mid x)}\!\left[\exp(r(x,y')/\beta)\right].
\end{equation}
For any $\pi\ll\pi_{\text{\normalfont ref}}$, the prompt-wise objective equals
\begin{equation}
    -\beta\KL\!\left(
        \pi(\cdot\mid x)
        \middle\|
        \frac{\pi_{\text{\normalfont ref}}(\cdot\mid x)\exp(r(x,\cdot)/\beta)}{Z_\beta(x)}
    \right)
    +
    \beta\log Z_\beta(x).
\end{equation}
The second term is independent of $\pi$, and the KL term is uniquely minimized at the normalized Boltzmann reference tilt.
\end{proof}

\begin{proof}[Proof of \cref{thm:zero-temperature-accuracy-projection}]
For a binary verifier, $r(x,y)=1$ on $\mathcal Y_+(x)$ and $r(x,y)=-1$ on $\mathcal Y_-(x)$.
The normalizer in \cref{eq:kl-rlvr-finite-temperature-path} is
\begin{equation}
    Z_\beta(x)=\pirefplus(x)e^{1/\beta}+(1-\pirefplus(x))e^{-1/\beta}.
\end{equation}
If $y\in \mathcal Y_+(x)$, then $\pibetastar(y\mid x)\to\pi_{\text{\normalfont ref}}(y\mid x)/\pirefplus(x)$.
If $y\in \mathcal Y_-(x)$, then $\pibetastar(y\mid x)\to0$.
Thus the KL path converges to the reference policy conditioned on correct responses.
\end{proof}

\begin{proof}[Proof of the minimum-KL characterization in \cref{eq:minimum-kl-unit-verifier-accuracy}]
Fix a policy $\pi\ll\pi_{\text{\normalfont ref}}$ with $\pi(\mathcal Y_+(x)\mid x)=1$.
On $\mathcal Y_+(x)$, the reference policy conditioned on correct responses is
\begin{equation}
    \pi_{\text{\normalfont ref}}(y\mid x,\,y\in \mathcal Y_+(x))
    =
    \frac{\pi_{\text{\normalfont ref}}(y\mid x)}{\pirefplus(x)}\ind{r(x,y)=1}.
\end{equation}
Because $\pi$ places all mass on $\mathcal Y_+(x)$,
\begin{equation}
    \KL\!\left(\pi(\cdot\mid x)\middle\|\pi_{\text{\normalfont ref}}(\cdot\mid x)\right)
    =
    \KL\!\left(\pi(\cdot\mid x)\middle\|\pi_{\text{\normalfont ref}}(\cdot\mid x,\,y\in \mathcal Y_+(x))\right)
    -\log \pirefplus(x).
\end{equation}
The second term is independent of $\pi$, and the first term is uniquely minimized by the reference policy conditioned on $\mathcal Y_+(x)$.
This policy is exactly $\pi^\star(\cdot\mid x)$.
\end{proof}

\begin{proof}[Proof of \cref{prop:finite-temperature-accuracy-gap}]
For a binary verifier, the normalizer of the finite-temperature target is
\begin{equation}
    Z_\beta(x)=\pirefplus(x)e^{1/\beta}+(1-\pirefplus(x))e^{-1/\beta}.
\end{equation}
Therefore its prompt-level verifier accuracy is
\begin{equation}
    (\pibetastar)^+(x)
    =
    \frac{\pirefplus(x)e^{1/\beta}}
    {\pirefplus(x)e^{1/\beta}+(1-\pirefplus(x))e^{-1/\beta}}
    =
    \frac{\pirefplus(x)e^{2/\beta}}
    {\pirefplus(x)e^{2/\beta}+1-\pirefplus(x)}.
\end{equation}
Subtracting this quantity from one gives the displayed expression for $1-(\pibetastar)^+(x)$.
Because $\pirefplus(x)\in(0,1)$ and $\beta>0$, the finite-temperature gap is strictly positive.
By \cref{eq:accuracy-optimal-reference-projection}, $\pi^\star$ is supported on $\mathcal Y_+(x)$, so $(\pi^\star)^+(x)=1$ and $1-(\pi^\star)^+(x)=0$.
\end{proof}

\begin{proof}[Proof of \cref{cor:temperature-required-for-target-accuracy}]
Substitute \cref{eq:finite-temperature-accuracy-gap} into the required accuracy-gap condition.
Solving
\begin{equation}
    \frac{1-\pirefplus(x)}
    {\pirefplus(x)e^{2/\beta}+1-\pirefplus(x)}
    \le\epsilon
\end{equation}
for the boosted positive mass gives
\begin{equation}
    \pirefplus(x)e^{2/\beta}
    \ge
    \frac{1-\epsilon}{\epsilon}(1-\pirefplus(x)),
\end{equation}
which proves the equivalence.
\end{proof}

\subsection{\ours{} Policy Consistency}\label{appx:proof-of-apex-optimal-target}
\begin{proof}[Proof of \cref{thm:apex-policy-consistency}]
Fix a prompt $x$ with $\pirefplus(x)>0$, and write $v(y)=\pi(y\mid x)/\pi_{\text{\normalfont ref}}(y\mid x)$ for the reference-relative density ratio induced by a candidate policy.
Feasibility requires $v(y)\ge0$ and $\E_{y\sim\pi_{\text{\normalfont ref}}(\cdot\mid x)}[v(y)]=1$.
Let $c(x)=\beta\log Z_\beta(x)$ denote the prompt-only KL-coordinate intercept, so the policy-implied score is $f_\pi(x,y)=\beta\log v(y)+c(x)$.
The prompt-conditioned \ours{} risk separates over the positive and negative verifier regions as
\begin{equation}
    \mathcal L_{\ourslabel}(v\mid x)
    =
    \E_{y\sim\pi_{\text{\normalfont ref}}(\cdot\mid x)}
    \!\left[
        \ind{r=1}h_+(v(y))+\ind{r=-1}h_-(v(y))
    \right],
\end{equation}
where
\begin{equation}
    h_+(t)=\log(1+e^{-c(x)}t^{-\beta}),
    \qquad
    h_-(t)=\log(1+e^{c(x)}t^\beta).
\end{equation}
The function $h_-(t)$ is increasing, while $h_+(t)$ is decreasing and strictly convex on $t>0$.
If a feasible $v$ assigns positive density to $\mathcal Y_-(x)$, shifting an infinitesimal amount of that density to $\mathcal Y_+(x)$ decreases the negative-region loss and also lowers the positive-region loss because $h_+$ is decreasing.
Every minimizer therefore places zero density on $\mathcal Y_-(x)$.
The feasibility constraint then reduces to
\begin{equation}
    \E_{y\sim\pi_{\text{\normalfont ref}}(\cdot\mid x)}
    \!\left[v(y)\ind{r(x,y)=1}\right]
    =
    1.
\end{equation}
Equivalently, under the reference policy conditioned on $\mathcal Y_+(x)$, the conditional mean of $v$ is $1/\pirefplus(x)$.
Within the correct region, Jensen's inequality and the strict convexity of $h_+$ give
\begin{equation}
    \E_{y\sim\pi_{\text{\normalfont ref}}(\cdot\mid x,\,y\in\mathcal Y_+(x))}
    \!\left[h_+(v(y))\right]
    \ge
    h_+\!\left(
        \E_{y\sim\pi_{\text{\normalfont ref}}(\cdot\mid x,\,y\in\mathcal Y_+(x))}
        \!\left[v(y)\right]
    \right)
    =
    h_+(1/\pirefplus(x)),
\end{equation}
with equality only when $v(y)=1/\pirefplus(x)$ almost surely on $\mathcal Y_+(x)$.
The unique minimizing density ratio is therefore
\begin{equation}
    v^\star(y)=\frac{\ind{r(x,y)=1}}{\pirefplus(x)},
    \qquad
    \pi(y\mid x)=\frac{\pi_{\text{\normalfont ref}}(y\mid x)}{\pirefplus(x)}\ind{r(x,y)=1}.
\end{equation}
This induced policy is exactly the accuracy-optimal reference projection $\pi^\star(\cdot\mid x)$.
\end{proof}

\subsection{Finite-Sample Accuracy Gap and Ratio Efficiency}\label{appx:proof-of-apex-finite-sample-accuracy-gap}
\begin{proof}[Proof of \cref{thm:accuracy-gap-identity}]
By the definition of $\piplus{\pi_\theta}(x)$ and $\mathcal Y_-(x)=\{y:r(x,y)=-1\}$,
\begin{equation}
    1-\piplus{\pi_\theta}(x)
    =
    \pi_\theta(\mathcal Y_-(x)\mid x).
\end{equation}
Since $\pi_\theta\ll\pi_{\text{\normalfont ref}}$, the same quantity can be written under reference sampling as
\begin{equation}
    \E_{y\sim\pi_{\text{\normalfont ref}}(\cdot\mid x)}
    \!\left[
    \frac{\pi_\theta(y\mid x)}{\pi_{\text{\normalfont ref}}(y\mid x)}
    \ind{r(x,y)=-1}
    \right],
\end{equation}
which proves the identity.
\end{proof}

\begin{lemma}[Mixed-Correctness Case-Control Reduction]\label{lem:mixed-correctness-case-control-reduction}
For a prompt $x$ with $0<\pirefplus(x)<1$, the positive and negative conditional reference laws are
\begin{equation}
    d^+(y\mid x)=\frac{\pi_{\text{\normalfont ref}}(y\mid x)\ind{r(x,y)=1}}{\pirefplus(x)},
    \qquad
    d^-(y\mid x)=\frac{\pi_{\text{\normalfont ref}}(y\mid x)\ind{r(x,y)=-1}}{1-\pirefplus(x)} .
\end{equation}
For a retained group with correct-response fraction $q\in(0,1)$, the prompt-conditioned population limit of the mixed binary correctness likelihood is
\begin{equation}
    \mathcal L_q(f\mid x)
    =
    q\E_{y\sim d^+(\cdot\mid x)}\!\left[\ell_{\ourslabel}(+1,f(x,y))\right]
    +
    (1-q)\E_{y\sim d^-(\cdot\mid x)}\!\left[\ell_{\ourslabel}(-1,f(x,y))\right].
\end{equation}
The Bayes score for this risk differs from the posterior-odds score separating $d^+(\cdot\mid x)$ and $d^-(\cdot\mid x)$ only by a prompt-only intercept.
\end{lemma}

\begin{proof}[Proof of \cref{lem:mixed-correctness-case-control-reduction}]
Conditioning the retained rollout group on its observed label composition gives the positive law $d^+(\cdot\mid x)$ and the negative law $d^-(\cdot\mid x)$.
The empirical class fraction $q$ changes only the class prior of this binary classification problem.
For logistic loss, that prior changes the Bayes logit by the prompt-constant shift $\log(q/(1-q))$.
The shift cancels when the reference-relative score is normalized into a policy.
\end{proof}

\begin{proof}[Proof of \cref{thm:apex-mixed-correctness-accuracy-gap}]
Fix a prompt $x$ and suppress it from the notation.
Let $\mathcal L_q$ be the case-control population risk in \cref{lem:mixed-correctness-case-control-reduction}.
By the lemma, changing $q$ changes only the prompt-level intercept of the Bayes score, so the normalized policy target remains the accuracy-optimal reference projection.
Let $\hat\theta$ be an exact empirical minimizer over the bounded accuracy-projection score class.
Under the stated local curvature and effective-dimension assumptions, the standard fast-rate bound for locally strongly curved logistic empirical risk minimization gives, with probability at least $1-\delta$,
\begin{equation}
    \mathcal L_q(f_{\hat\theta})-\inf_{f\in\mathcal F}\mathcal L_q(f)
    \le
    C
    \frac{d_{\text{\normalfont eff}}+\log(1/\delta)}{Nq(1-q)}.
\end{equation}
The factor $q(1-q)$ is the binary case-control curvature supplied by observing both verifier classes.
Under realizability, the best class member induces $\pi^\star$ up to a prompt-only shift, so no approximation term appears.
The calibrated surrogate-transfer condition in the theorem statement converts logistic excess risk into the remaining negative density in \cref{eq:accuracy-gap-identity}, which gives
\begin{equation}
    1-\piplus{\pi_{\hat\theta}}(x)
    \lesssim
    \frac{d_{\text{\normalfont eff}}+\log(1/\delta)}{Nq(1-q)}.
\end{equation}
\end{proof}

The surrogate-transfer step can be stated directly on a bounded density-ratio class.
Let $v(y)=\pi_\theta(y\mid x)/\pi_{\text{\normalfont ref}}(y\mid x)$ and assume $0\le v(y)\le e^S$.
If $v^\star(y)=\ind{r(x,y)=1}/\pirefplus(x)$, then the prompt-wise logistic excess risk bounds the remaining negative mass through the inequality
\begin{equation}
    \mathcal L_{\ourslabel}(v\mid x)-\mathcal L_{\ourslabel}(v^\star\mid x)
    \ge
    c_{\beta,x,S}
    \E_{y\sim\pi_{\text{\normalfont ref}}(\cdot\mid x)}
    \!\left[v(y)\ind{r(x,y)=-1}\right],
\end{equation}
for a positive constant $c_{\beta,x,S}$.
The inequality follows because the positive-region part is minimized by the Jensen-optimal constant $v=1/\pirefplus(x)$, while on the negative region
\begin{equation}
    \log(1+e^{c(x)}v(y)^\beta)\ge c_{\beta,x,S}v(y)
\end{equation}
on the bounded range.
The right-hand side is exactly the accuracy gap by \cref{eq:accuracy-gap-identity}.

The main theorem isolates the statistical accuracy-gap term.
In the appendix setting, two standard residuals can be added.
Relaxing realizability adds a calibrated misspecification term $\epsilon_{\text{\normalfont app}}$.
Replacing exact empirical optimization with a $T$-step optimizer satisfying a local PL inequality with curvature proportional to $q(1-q)$ adds an optimization residual of the form
\begin{equation}
    \epsilon_{\text{\normalfont opt}}(T,q)
    \lesssim
    (1-\alpha_{\text{\normalfont sgd}}\mu_0 q(1-q))^T\Delta_0
    +
    \frac{\alpha_{\text{\normalfont sgd}}\beta^2G^2}{B}.
\end{equation}
These residuals enter additively and do not change the $Nq(1-q)$ evidence term emphasized in the main text.

\begin{proof}[Proof of \cref{cor:apex-ratio-efficiency}]
For fixed $N$, $d_{\text{\normalfont eff}}$, and $\delta$, the only $q$-dependent term in \cref{eq:apex-mixed-correctness-accuracy-gap} is $1/[q(1-q)]$.
The product $q(1-q)$ is maximized over $q\in(0,1)$ at $q=1/2$, which proves the stated minimizer.
\end{proof}

A variance-refined version gives the usual Neyman allocation when the two conditional classes have unequal leading variances.
If the leading class-conditional term is $\mathcal V_+/q+\mathcal V_-/(1-q)$, minimizing it gives
\begin{equation}
    q
    =
    \frac{\sqrt{\mathcal V_+}}{\sqrt{\mathcal V_+}+\sqrt{\mathcal V_-}} .
\end{equation}
Additional terms that account for correct-response support, such as a term proportional to $1/(Nq)$, shift the empirical optimum toward mixed-correctness groups with more correct responses.

\subsection{Weighted-SFT Baseline Theory}\label{appx:proof-of-weighted-sft-bias-variance}
Weighted and rejection-sampling SFT baselines provide the comparison family used in the experiments.
They fit nonnegative reweighted imitation distributions, whereas the Bernoulli density-ratio objective uses signed label information.
For this comparison family, the population policy has the reference-relative density ratio
\begin{equation}
    \rho_w(x,y)
    =
    \frac{w(x,y)}
    {\E_{y'\sim\pi_{\text{\normalfont ref}}(\cdot\mid x)}[w(x,y')]},
    \qquad
    w(x,y)\ge0.
\end{equation}
This formula is specific to nonnegative weighted or filtered imitation objectives and does not describe offline RLVR in general.

\begin{proposition}[Weighted-SFT Bias-Variance Tradeoff]\label{prop:weighted-sft-bias-variance}
For the exact two-level weighted-SFT empirical minimizer with correct-response fraction $q$ and correct-to-incorrect weight ratio $R$, the learned policy $\hat\pi_R$ satisfies, with probability at least $1-\delta$,
\begin{equation}\label{eq:weighted-sft-bias-variance}
    1-\piplus{\hat\pi_R}(x)
    \le
    \frac{1-q}{qR+1-q}
    +
    C_w
    \frac{qR^2+1-q}{(qR+1-q)^2}
    \frac{d_{\text{\normalfont eff}}+\log(1/\delta)}{N}.
\end{equation}
\end{proposition}

\begin{proof}
For a retained group with correct-response fraction $q$, a two-level weighted-SFT target assigns total normalized prompt-level verifier accuracy
\begin{equation}
    Q_R(q)
    =
    \frac{qR}{qR+1-q}.
\end{equation}
Its population target accuracy gap is therefore $\Delta_R(q)=(1-q)/(qR+1-q)$.
The normalized sample weight is $R/(qR+1-q)$ on correct responses and $1/(qR+1-q)$ on incorrect responses, so the normalized second moment is
\begin{equation}
    M_2(q,R)
    =
    \frac{qR^2+1-q}{(qR+1-q)^2}.
\end{equation}
Standard weighted empirical-risk concentration multiplies the unweighted $d_{\text{\normalfont eff}}/N$ statistical term by this second moment, proving \cref{eq:weighted-sft-bias-variance}.
As $R\to\infty$, the target bias vanishes and $M_2(q,R)\to1/q$, giving the correct-only rejection-sampling limit.
\end{proof}

\begin{theorem}[Stable Nonnegative Imitation Barrier]\label{thm:stable-weighted-sft-lower-bound}
For a binary verifier with correct-response set $\mathcal Y_+(x)$ and reference verifier accuracy $\pirefplus(x)$, every nonnegative weighted-imitation policy with $\E_{y\sim\pi_{\text{\normalfont ref}}(\cdot\mid x)}[\rho_w(x,y)^2]\le M$ satisfies
\begin{equation}
    \piplus{\pi_w}(x)\le\sqrt{M\pirefplus(x)},
    \qquad
    \piplus{\pi_w}(x)\ge1-\varepsilon\ \Longrightarrow\ M\ge\frac{(1-\varepsilon)^2}{\pirefplus(x)}.
\end{equation}
\end{theorem}

\begin{proof}
For a binary verifier,
\begin{equation}
    \piplus{\pi_w}(x)
    =
    \E_{y\sim\pi_{\text{\normalfont ref}}(\cdot\mid x)}
    \!\left[\rho_w(x,y)\ind{y\in \mathcal Y_+(x)}\right].
\end{equation}
Cauchy's inequality gives
\begin{equation}
    \piplus{\pi_w}(x)
    \le
    \sqrt{
    \E_{y\sim\pi_{\text{\normalfont ref}}(\cdot\mid x)}[\rho_w(x,y)^2]
    \pi_{\text{\normalfont ref}}(\mathcal Y_+(x)\mid x)
    }
    \le
    \sqrt{M\pirefplus(x)}.
\end{equation}
The lower bound on $M$ follows by rearranging this inequality under $\piplus{\pi_w}(x)\ge1-\varepsilon$.
\end{proof}

For binary verifier rewards, \bolt{} is a representative finite-temperature member of this weighted-SFT family.
Its empirical prompt-wise weights reduce to
\begin{equation}
    \hat w_+(k)=\frac{N e^{2/\beta}}{k e^{2/\beta}+N-k},
    \qquad
    \hat w_-(k)=\frac{N}{k e^{2/\beta}+N-k},
\end{equation}
where $k$ is the number of correct responses in a group of size $N$.
When $k=0$, every incorrect response has $\hat w_-(0)=1$, so the empirical objective on that group becomes ordinary SFT on mistaken completions.
When $k>0$ and $\beta\downarrow0$, the objective approaches correct-only rejection sampling and inherits the $1/q$-type variance described in \cref{prop:weighted-sft-bias-variance}.

\subsection{Logged-Support Boundaries and Local Dynamics}\label{appx:proof-of-apex-correct-set-limit}
The support boundary follows directly from the accuracy-projection form and explains why the experiments treat all-incorrect groups as a separate regime.
For $p=\pirefplus(x)>0$, the least reference-distorting policy under the unit-accuracy constraint is
\begin{equation}
    \pi^\star(y\mid x)
    =
    \pi_{\text{\normalfont ref}}(y\mid x,\,y\in\mathcal Y_+(x))
    =
    \frac{\pi_{\text{\normalfont ref}}(y\mid x)}{p}\ind{r(x,y)=1}.
\end{equation}
If $p=0$, no policy absolutely continuous with respect to $\pi_{\text{\normalfont ref}}(\cdot\mid x)$ can place probability one on $\mathcal Y_+(x)$.
For $N$ independent reference rollouts, the logged correct-response count is defined by
\begin{equation}
    k(x)=\sum_{i=1}^{N}\ind{y_i\in\mathcal Y_+(x)}
\end{equation}
and satisfies $\Pr[k(x)=0]=(1-\pirefplus(x))^N$.
On the event $k(x)=0$, the observed batch has no correct-response anchor for the numerator of the accuracy-projection density ratio.
This limitation can be formalized through an indistinguishability argument.
Two verifier worlds can agree on all observed incorrect labels while assigning correctness to two disjoint unobserved regions of reference support.
Any offline-only algorithm outputs the same policy in both worlds, so it cannot guarantee unit accuracy in both.
Thus an all-incorrect logged group marks a support and coverage boundary and does not establish that no correct completion exists.

\begin{proposition}[Bounded Correctness Evidence]\label{prop:appx-apex-mixed-prompts}
Let $u_\theta(x,y)=\log(\pi_\theta(y\mid x)/\pi_{\text{\normalfont ref}}(y\mid x))$ and $s(x,y)=r(x,y)\in\{-1,+1\}$.
For each sample, the \ours{} loss satisfies
\begin{equation}
    -\frac{\partial \ell_{\ourslabel}}{\partial u_\theta}
    =
    s(x,y)\beta\sigma(-s(x,y)f_\theta(x,y)),
    \qquad
    \left|\frac{\partial \ell_{\ourslabel}}{\partial u_\theta}\right|\le\beta .
\end{equation}
For a mixed binary prompt with $\pirefplus(x)\in(0,1)$, correct responses have a negative loss derivative and incorrect responses have a positive loss derivative at reference initialization $u_\theta=0$.
Gradient descent therefore raises the reference-relative density of correct responses and lowers that of incorrect responses, with bounded per-sample magnitude.
\end{proposition}

\begin{proof}
Since $f_\theta(x,y)=\beta u_\theta(x,y)+\beta\log Z_\beta(x)$, direct differentiation gives
\begin{equation}
    \frac{\partial\ell_{\ourslabel}}{\partial u_\theta}
    =
    -\beta s(x,y)\sigma(-s(x,y)f_\theta(x,y)).
\end{equation}
The magnitude bound follows from $\sigma(\cdot)\in[0,1]$.
At reference initialization, $u_\theta=0$ and $f_\theta(x,y)=\beta\log Z_\beta(x)$.
For a mixed binary prompt, $\beta\log Z_\beta(x)\in(-1,1)$.
If $r=1$, the derivative is $-\beta\sigma(-\beta\log Z_\beta(x))<0$.
If $r=-1$, the derivative is $\beta\sigma(\beta\log Z_\beta(x))>0$.
The signs give the stated gradient-descent directions.
\end{proof}

\begin{proposition}[Direct Incorrect-Response Dynamics]\label{prop:appx-apex-incorrect-response-dynamics}
Consider one small gradient step from $\theta_0$ on a fixed rollout group, with the common factor $1/N$ absorbed into the step size $\alpha_{\text{\normalfont step}}$.
Let $\phi_i=\nabla_\theta\log\pi_{\theta_0}(y_i\mid x)$, $K_{ij}=\langle\phi_i,\phi_j\rangle$, and $s_i=r(x,y_i)$.
For a nonnegative weighted-SFT objective,
\begin{equation}
    \Delta_w\log\pi(y_j\mid x)
    =
    \alpha_{\text{\normalfont step}}\sum_i \hat w_i K_{ji}.
\end{equation}
For \ours{},
\begin{equation}
    \Delta_{\ourslabel}\log\pi(y_j\mid x)
    =
    \alpha_{\text{\normalfont step}}\sum_i s_i\omega_i K_{ji},
    \qquad
    \omega_i=\beta\sigma(-s_i f_{\theta_0}(x,y_i))>0.
\end{equation}
For an incorrect sample $j$, the weighted-SFT self-term is $+\alpha_{\text{\normalfont step}}\hat w_jK_{jj}\ge0$, whereas the \ours{} self-term is $-\alpha_{\text{\normalfont step}}\omega_jK_{jj}<0$ whenever $K_{jj}>0$.
\end{proposition}

\begin{proof}
The weighted-SFT loss has first-order update direction $\sum_i\hat w_i\nabla_\theta\log\pi_{\theta_0}(y_i\mid x)$, which gives the displayed kernel expansion after Taylor expanding $\log\pi_\theta(y_j\mid x)$.
For \ours{}, \cref{prop:appx-apex-mixed-prompts} gives the update coefficient $s_i\omega_i$ on the same log-probability feature $\phi_i$.
If $s_j=-1$, the self-term changes sign under \ours{} but remains nonnegative under weighted SFT.
\end{proof}

\subsection{One-Label Prompt Boundary Calculations}\label{appx:proof-of-apex-one-label-prompts}
When $\pirefplus(x)=0$ or $\pirefplus(x)=1$, the verifier reward is constant over the reference support, so the KL-regularized finite-temperature optimizer is the reference policy.
The sample-level \ours{} derivatives are nevertheless nonzero. All-incorrect samples are pushed downward in log-density ratio, and all-correct samples are pushed upward.
This local pressure is well defined in mixed groups because normalization and opposite labels identify the density-ratio direction, but a finite group containing only one label does not supply the same contrast.

The all-incorrect population objective illustrates the boundary.
Let $v(y)=\pi(y\mid x)/\pi_{\text{\normalfont ref}}(y\mid x)$ with $v\ge0$ and $\E_{\pi_{\text{\normalfont ref}}}[v]=1$.
If $\pirefplus(x)=0$, then $r=-1$ and the prompt-wise loss is
\begin{equation}
    \mathcal L_{\ourslabel}(v\mid x)
    =
    \E_{y\sim\pi_{\text{\normalfont ref}}(\cdot\mid x)}
    \!\left[\log(1+e^{-1}v(y)^\beta)\right].
\end{equation}
If the reference distribution admits sets $E_\epsilon$ with probability $\epsilon$, the feasible density $v_\epsilon(y)=\epsilon^{-1}\ind{y\in E_\epsilon}$ has loss
\begin{equation}
    \mathcal L_{\ourslabel}(v_\epsilon\mid x)
    =
    \epsilon\log(1+e^{-1}\epsilon^{-\beta})
    \to0
    \qquad(\epsilon\downarrow0).
\end{equation}
Thus the all-incorrect objective can assign a lower loss to concentration on arbitrarily small reference-supported regions than to the reference density ratio $v\equiv1$.
This calculation justifies filtering all-incorrect groups in the large-scale offline experiments because the logged group provides incorrect-side evidence but no observed correct-response support for the accuracy-projection numerator.

All-correct groups have a different boundary.
When $\pirefplus(x)=1$, the loss is
\begin{equation}
    \mathcal L_{\ourslabel}(v\mid x)
    =
    \E_{y\sim\pi_{\text{\normalfont ref}}(\cdot\mid x)}
    \!\left[\log(1+e^{-1}v(y)^{-\beta})\right],
    \qquad
    \E_{\pi_{\text{\normalfont ref}}}[v]=1.
\end{equation}
The integrand is strictly convex in $v>0$, so Jensen's inequality makes $v\equiv1$ the population minimizer.
Finite samples still create upward pressure on observed correct completions, which explains why all-correct groups can act as ordinary imitation data but provide little incorrect-response contrast.

\subsection{SGD Stationarity Bound}\label{appx:proof-of-apex-convergence}
The main accuracy-gap theorem assumes exact empirical optimization to isolate the statistical role of mixed-correctness evidence in its stated rate.
The following stationarity bound records the standard finite-step term for the empirical \ours{} objective.

\begin{assumption}[Bounded Log-Density-Ratio Gradient]\label{assump:apex-bounded-2}
For each prompt $x$ and response $y$, the gradient of $u_\theta(x,y)=\log(\pi_\theta(y\mid x)/\pi_{\text{\normalfont ref}}(y\mid x))$ satisfies the bound $\|\nabla_\theta u_\theta(x,y)\|\le G$.
\end{assumption}

\begin{assumption}[Lipschitz Smoothness]\label{assump:apex-smoothness}
The population loss $\mathcal L_{\ourslabel}$ is $L$-smooth in $\theta$.
\end{assumption}

\begin{theorem}[SGD Stationarity Bound]\label{thm:apex-convergence}
Let $B$ be the batch size and $\alpha_{\text{\normalfont sgd}}\le1/L$ be the SGD step size for the empirical \ours{} objective in \cref{alg:apex}.
Under \cref{assump:apex-bounded-2,assump:apex-smoothness},
\begin{equation}
    \frac{1}{T}\sum_{t=0}^{T-1}\E\!\left[\|\nabla \mathcal L_{\ourslabel}(\theta_t)\|^2\right]
    \le
    \frac{2\Delta_0}{\alpha_{\text{\normalfont sgd}} T}
    +
    \frac{L\alpha_{\text{\normalfont sgd}}\beta^2G^2}{B},
\end{equation}
where $\Delta_0=\mathcal L_{\ourslabel}(\theta_0)-\inf_\theta \mathcal L_{\ourslabel}(\theta)$.
\end{theorem}

\begin{proof}
For one sample, $\ell_{\ourslabel}(r,f)=\log(1+\exp[-rf])$ satisfies
\begin{equation}
    \left|\frac{\partial\ell_{\ourslabel}}{\partial f}\right|
    =
    |r\sigma(-rf)|
    \le1.
\end{equation}
Since $f_\theta(x,y)=\beta u_\theta(x,y)+\beta\log Z_\beta(x)$, the per-sample gradient norm is at most $\beta G$.
The minibatch gradient is unbiased for $\nabla\mathcal L_{\ourslabel}(\theta_t)$ and has conditional variance at most $\beta^2G^2/B$.
Smoothness gives
\begin{equation}
    \E_t[\mathcal L_{\ourslabel}(\theta_{t+1})]
    \le
    \mathcal L_{\ourslabel}(\theta_t)
    -
    \alpha_{\text{\normalfont sgd}}\|\nabla\mathcal L_{\ourslabel}(\theta_t)\|^2
    +
    \frac{L\alpha_{\text{\normalfont sgd}}^2}{2}
    \E_t[\|\hat g_t\|^2].
\end{equation}
Combining this bound with $\alpha_{\text{\normalfont sgd}}\le1/L$ and summing over $t=0,\ldots,T-1$ proves the claim.
\end{proof}

\section{Additional Experimental Evidence}\label{appx:additional-experiments}

\subsection{Controlled Study of Accuracy-Gap Scaling}\label{appx:exp-accuracy-gap}

We conduct a controlled synthetic experiment to study the effects of sample size $N$ and correct-response fraction $q$ on the accuracy gap, as captured by the $1/[Nq(1-q)]$ term in \cref{thm:apex-mixed-correctness-accuracy-gap}.
For a fixed prompt, the response space consists of $4096$ equally spaced points in $[0,1)$, each with reference probability $1/4096$.
A deterministic verifier labels responses in $[0.2,0.7)$ as correct and all others as incorrect, so each class carries half the reference probability mass.
We train \ours{} with $\beta=0.1$ using a Fourier policy $\pi_\theta(y)\propto\pi_{\text{\normalfont ref}}(y)\exp(\theta^\top\phi_d(y))$, where $\phi_d$ contains $d\in\{32,64\}$ sine and cosine features and $\theta\in[-20,20]^d$.
Each group contains $Nq$ correct and $N(1-q)$ incorrect responses sampled from the corresponding reference conditionals.
We keep the population objective fixed by weighting the two class-conditional losses equally and setting the score intercept using the fixed prior $q_0=0.5$.

\begin{figure}[htbp]
    \centering
    \includegraphics[width=0.85\textwidth]{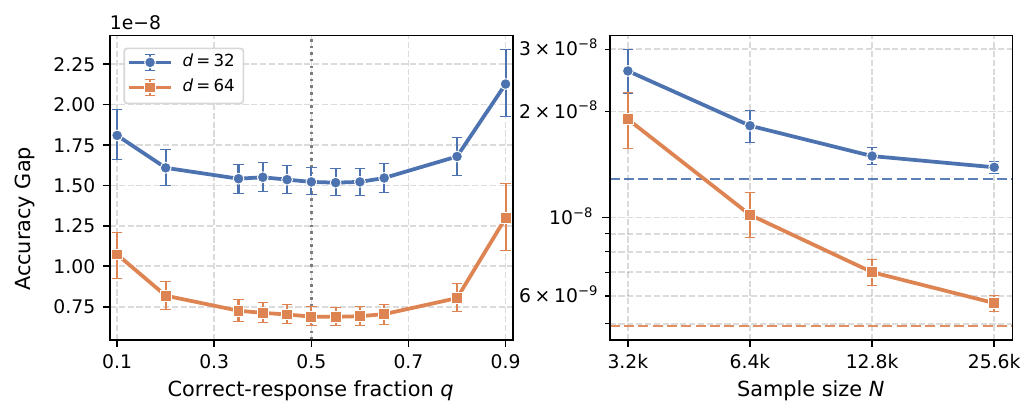}
    \caption{Accuracy gap versus correct-response fraction (left, $N=12800$) and sample size (right, $q=0.5$).
    Each condition is evaluated over $500$ trials.
    Points show trial means with pointwise $95\%$ bootstrap confidence intervals.
    The dashed horizontal lines in the right panel show the accuracy gaps of policies fitted to the full population objective.}
    \label{fig:accuracy-gap-study}
\end{figure}

We first fix $N=12800$ and vary $q$ over $11$ values between $0.1$ and $0.9$.
In each trial, we optimize the policy and compute its accuracy gap exactly as $G(\theta)=1-\pi_\theta^+=\sum_{y:r(y)=-1}\pi_\theta(y)$.
\Cref{fig:accuracy-gap-study} (left) shows a broad U-shaped dependence on $q$, with the smallest gaps near $q=0.5$.

We then fix $q=0.5$ and vary $N$ over $\{3200,6400,12800,25600\}$.
As shown in \cref{fig:accuracy-gap-study} (right), the accuracy gap decreases monotonically with $N$, approaching the population benchmark for each policy dimension.
Together, these trends support the benefits of balanced label composition and larger sample sizes predicted by the $1/[Nq(1-q)]$ term.

\subsection{All-Incorrect GSM8K Boundary Study}\label{appx:exp-all-incorrect}

The all-incorrect split isolates the offline support boundary and is not intended to represent a typical training regime.
Every response in the retained prompt group is incorrect, so the logged data provide incorrect-side evidence without correct-response support.
The boundary calculation in \cref{appx:proof-of-apex-one-label-prompts} gives the same explanation at the population-objective level. All-incorrect \ours{} training can favor concentration on part of the support when no observed correct response determines the numerator.
Filtering all-incorrect groups in the large-scale experiment therefore enforces a support-and-coverage restriction and is not simply a data-cleaning heuristic.

\begin{figure}[H]
    \centering
    \includegraphics[width=0.85\textwidth]{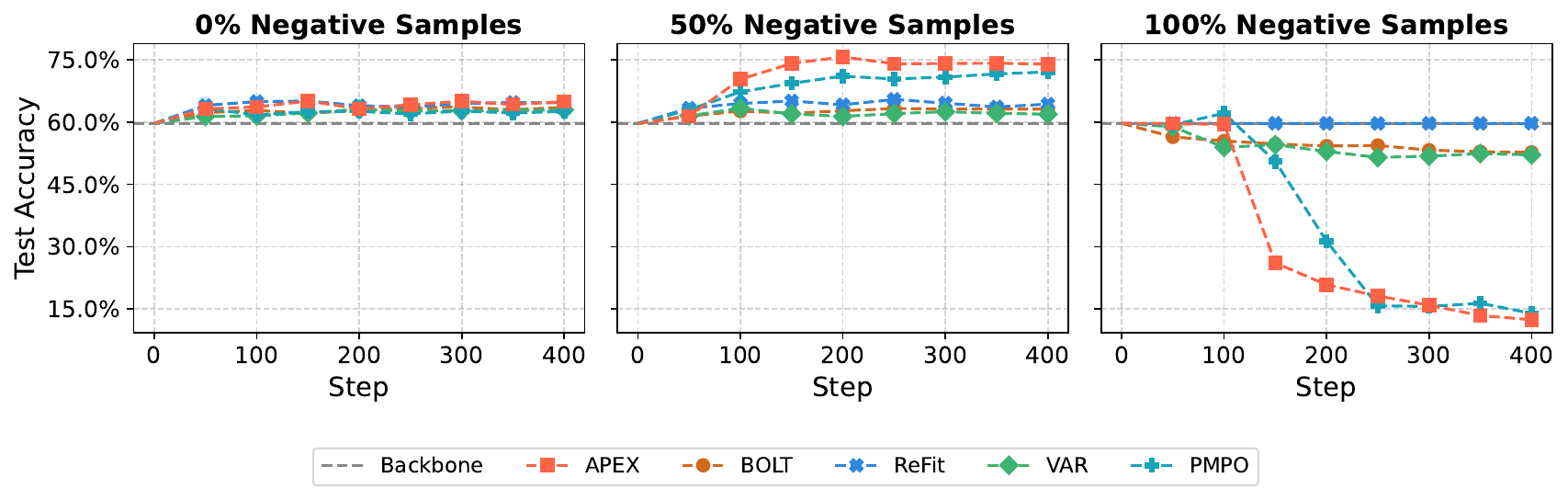}
    \caption{All-incorrect groups expose the offline support boundary.
    The panels report test accuracy during training for \ours{}, \bolt{} \citep{bolt}, ReFit \citep{refit}, VAR \citep{var}, and PMPO \citep{pmpo} under different correct-incorrect ratios, including the all-incorrect split.
    The dashed horizontal line is the \texttt{Qwen2.5-Math-1.5B} backbone.}
    \label{fig:gsm8k-neg-0}
\end{figure}
\FloatBarrier

\subsection{General-Capability Retention Study}\label{appx:exp-catastrophic-forgetting}
The incorrect-label signal in \ours{} could improve math accuracy by over-specializing the model to verifier-labeled reasoning data.
The retention study tests this alternative explanation by evaluating the BigMath-tuned checkpoints from \cref{sec:exp-large-scale} on PIQA, HellaSwag, WinoGrande, and RACE, four general language understanding benchmarks.

\begin{table}[H]
\centering
\caption{BigMath fine-tuning shows no distinctive forgetting penalty for \ours{}.
Scores report accuracy as a percentage on general language understanding benchmarks, and parentheses give percentage-point changes relative to the corresponding backbone.}
\label{tab:bigmath-forgetting}
\footnotesize
\definecolor{ForgetGainRed}{RGB}{150,0,0}
\newcommand{\forgetgain}[1]{\textcolor{ForgetGainRed}{\scriptsize (#1)}}
\begin{tabular}{@{}clcccc@{}}
\toprule
\textbf{Model} & \textbf{Method} & \textbf{PIQA} & \textbf{HellaSwag} & \textbf{WinoGrande} & \textbf{RACE} \\
\midrule
\multirow{7}{*}{\shortstack{Qwen2.5\\-Math-7B}}
& Backbone & 74.2 & 65.4 & 65.0 & 36.8 \\
& GRPO & 74.0 \forgetgain{-0.2} & 65.3 \forgetgain{-0.1} & 64.1 \forgetgain{-0.9} & 36.6 \forgetgain{-0.3} \\
& \bolt{} & 73.9 \forgetgain{-0.3} & 65.2 \forgetgain{-0.2} & 63.9 \forgetgain{-1.1} & 36.6 \forgetgain{-0.3} \\
& VAR & 73.7 \forgetgain{-0.5} & 65.2 \forgetgain{-0.2} & 63.9 \forgetgain{-1.1} & 36.6 \forgetgain{-0.3} \\
& ReFit & 73.7 \forgetgain{-0.5} & 65.2 \forgetgain{-0.2} & 63.3 \forgetgain{-1.7} & 36.7 \forgetgain{-0.1} \\
& PMPO & 73.9 \forgetgain{-0.3} & 65.4 \forgetgain{+0.0} & 64.2 \forgetgain{-0.8} & 36.3 \forgetgain{-0.6} \\
& \ours{} & 74.2 \forgetgain{-0.1} & 65.3 \forgetgain{-0.1} & 64.1 \forgetgain{-0.9} & 36.1 \forgetgain{-0.8} \\
\midrule
\multirow{7}{*}{\shortstack{Qwen3-8B}}
& Backbone & 79.5 & 78.7 & 71.3 & 42.3 \\
& GRPO & 79.1 \forgetgain{-0.4} & 78.5 \forgetgain{-0.2} & 72.1 \forgetgain{+0.8} & 41.6 \forgetgain{-0.7} \\
& \bolt{} & 79.2 \forgetgain{-0.3} & 78.6 \forgetgain{-0.1} & 71.3 \forgetgain{+0.1} & 41.4 \forgetgain{-0.9} \\
& VAR & 79.2 \forgetgain{-0.3} & 78.5 \forgetgain{-0.2} & 71.9 \forgetgain{+0.6} & 41.5 \forgetgain{-0.8} \\
& ReFit & 79.2 \forgetgain{-0.3} & 78.5 \forgetgain{-0.1} & 71.7 \forgetgain{+0.5} & 41.1 \forgetgain{-1.2} \\
& PMPO & 79.3 \forgetgain{-0.2} & 78.6 \forgetgain{-0.1} & 71.5 \forgetgain{+0.2} & 41.4 \forgetgain{-0.9} \\
& \ours{} & 79.2 \forgetgain{-0.3} & 78.5 \forgetgain{-0.2} & 72.0 \forgetgain{+0.7} & 41.5 \forgetgain{-0.8} \\
\bottomrule
\end{tabular}
\end{table}

The results in \cref{tab:bigmath-forgetting} show that \ours{} does not increase general-capability degradation relative to the offline baselines.
For both base models, the changes on general benchmarks remain small and comparable to those of \bolt{}, VAR, ReFit, PMPO, and GRPO.
The comparison supports the interpretation that the math gains in \cref{tab:bigmath-accuracy} arise from using the logged rollout groups for accuracy projection, with no broad degradation of non-math capability.

\section{Experimental Setup}\label{appx:exp-setup}
This section describes the setup for the GSM8K, BigMath, and Search-R1 experiments.
\subsection{Reference-Policy Rollout Data Generation}\label{appx:exp-data-generation}
Both math studies use the same two-stage generation-and-optimization protocol, matching \cref{alg:apex}.
For each training prompt $x$, the corresponding backbone model initializes the reference policy $\pi_{\text{\normalfont ref}}$, which samples a group of $N=8$ responses $\{y_i\}_{i=1}^{N}$.
Each response is then scored by the accuracy reward function and assigned a binary verifier reward $r_i=r(x,y_i)\in\{+1,-1\}$, where $+1$ denotes a correct final answer and $-1$ denotes an incorrect final answer.
Boltzmann-weighted baselines use the same binary utility $s(x,y)=r(x,y)$ and $s_i=s(x,y_i)$.
Thus \ours{} and all offline weighted-SFT baselines train on the same fixed response data, which keeps the comparison focused on the training objective without introducing differences in exploration.

For the ratio-stratified GSM8K study, \texttt{Qwen2.5-Math-1.5B} serves as both the reference policy and the initial trainable policy.
Responses are sampled for the GSM8K training prompts and then filtered by rejection sampling at the prompt-group level.
For a prescribed incorrect-response fraction, a prompt group is retained only when the empirical fraction of incorrect responses in $\{y_i\}_{i=1}^{N}$ matches that target.
This protocol creates ratio-stratified splits with different correct-incorrect ratios while holding the backbone model, reward function, and group size fixed.

For the large-scale study, $50$k prompts from BigMath are paired with two stronger backbones, \texttt{Qwen2.5-Math-7B} and \texttt{Qwen3-8B}.
Unlike the ratio-stratified GSM8K study, the BigMath study does not enforce a fixed correct-incorrect ratio.
The protocol keeps the naturally generated response groups and removes all-incorrect groups before offline training.
This filtering follows the logged-support boundary in \cref{sec:fixed-rollout-evidence-boundary}, under which the accuracy-projection numerator is observable only when incorrect-response labels are paired with at least one correct response.
After filtering, the same remaining prompt groups are used for \ours{}, \bolt{}, VAR, ReFit, and PMPO.

\subsection{Baselines}\label{appx:exp-baselines}
The math experiments compare \ours{} with four offline weighted-SFT baselines and one online RLVR baseline.
The offline methods train on the fixed response sets described in \cref{appx:exp-data-generation}.
Within the math experiments, the online baseline appears only in the large-scale study, where it uses the same training prompt split but generates new responses during policy optimization.

\bolt{} \citep{bolt} uses reward-weighted supervised fine-tuning with the empirical prompt-wise importance weight
\begin{equation}\label{eq:exp-bolt-weight}
    w_{\boltlabel}(x,y)
    =
    \frac{\exp(s(x,y)/\beta)}
    {\frac{1}{N}\sum_{n=1}^{N}\exp(s(x,y_n)/\beta)} .
\end{equation}
VAR \citep{var} is the reward-weighted alignment baseline derived from the KL-regularized target policy, with weight
\begin{equation}\label{eq:exp-var-weight}
    w_{\text{\normalfont VAR}}(x, y)
    =
    \frac{\pi_{\text{\normalfont ref}}(y\mid x)\exp(s(x,y)/\beta)}
    {\sum_{y'}\pi_{\text{\normalfont ref}}(y'\mid x)\exp(s(x,y')/\beta)} .
\end{equation}
ReFit \citep{refit} sets the sample-level training coefficient to the verifier reward, so
\begin{equation}\label{eq:exp-refit-weight}
    w_{\text{\normalfont ReFit}}(x,y)=r(x,y) .
\end{equation}
For each logged prompt group, PMPO \citep{pmpo} uses the accept-and-reject objective
\begin{equation}\label{eq:exp-pmpo-loss}
    \begin{aligned}
    \widehat{\Ls}_{\mathrm{PMPO}}(\theta\mid x)
    ={}&-\alpha\operatorname{Mean}_{i:r_i=+1}\log\pi_\theta(y_i\mid x) \\
    &+(1-\alpha)\operatorname{Mean}_{i:r_i=-1}\log\pi_\theta(y_i\mid x)
    +\beta_{\mathrm{PMPO}}\operatorname{Mean}_{i}K_i .
    \end{aligned}
\end{equation}
Here $K_i$ sums the categorical $\mathrm{KL}(\pi_{\text{\normalfont ref}}\|\pi_\theta)$ over response-token positions using the cached response prefixes and the full vocabulary.
We fix $\alpha=0.5$ and $\beta_{\mathrm{PMPO}}=0.5$ for all experiments.

GRPO \citep{grpo} is an online group-relative policy optimization baseline.
For a response group sampled from the current policy, it forms group-normalized advantages,
\begin{equation}\label{eq:exp-grpo-advantage}
    \hat A_i
    =
    \frac{r_i-\operatorname{Mean}(r)}{\operatorname{Std}(r)+\epsilon},
\end{equation}
and optimizes the clipped policy-ratio objective
\begin{equation}\label{eq:exp-grpo-objective}
    \hat{\Ls}_{\text{\normalfont GRPO}}(\theta\mid x)
    =
    -\frac{1}{N}\sum_{i=1}^N \min\left\{
    \hat A_i \frac{\pi_\theta(y_i\mid x)}{\pi_{\text{\normalfont ref}}(y_i\mid x)},
    \hat A_i \operatorname{clip}\left(\frac{\pi_\theta(y_i\mid x)}{\pi_{\text{\normalfont ref}}(y_i\mid x)}, 1-\epsilon, 1+\epsilon\right)
    \right\}.
\end{equation}

\begin{table}[H]
\renewcommand{\arraystretch}{1.2}
\centering
\small
\caption{Methods compared in the experiments.}
\label{tab:exp-method-comparison}
\begin{tabular}{p{0.13\textwidth}p{0.29\textwidth}p{0.48\textwidth}}
\toprule
Method & Learning Type & Objective \\
\midrule
GRPO & Online RLVR & Clipped policy objective \eqref{eq:exp-grpo-advantage} and \eqref{eq:exp-grpo-objective}. \\
\bolt{} & Offline weighted SFT & Empirical Boltzmann weights. \\
VAR & Offline weighted SFT & Reference-normalized reward weights. \\
ReFit & Offline weighted SFT & Reward-weighted fine-tuning. \\
PMPO & Offline binary feedback & Pos. / Neg. likelihood with reference KL \eqref{eq:exp-pmpo-loss}. \\
\ours{} & Offline accuracy projection & Bernoulli density-ratio objective. \\
\bottomrule
\end{tabular}
\end{table}

\subsection{Training Hyperparameters}\label{appx:exp-hyperparameters}
Within each experiment, all offline methods use a shared training configuration.
Using the same optimization budget for all offline objectives makes it easier to attribute the reported differences to the learning signal.
\Cref{tab:exp-hparams-ratio-stratified,tab:exp-hparams-large-scale,tab:exp-hparams-search-r1} report the settings for the GSM8K, BigMath, and Search-R1 experiments.

\begin{table}[H]
\centering
\caption{Hyperparameters for the ratio-stratified GSM8K experiment.}
\label{tab:exp-hparams-ratio-stratified}
\begin{tabular}{lc}
\toprule
Hyperparameter & Value \\
\midrule
Base model & \texttt{Qwen2.5-Math-1.5B} \\
Training dataset & \texttt{GSM8K} \citep{gsm8k} \\
Rollout group size $N$ & $8$ \\
Reward temperature $\beta$ & $0.1$ \\
Learning rate & $5e-6$ \\
Batch size & $128$ \\
Number of epochs & $1$ \\
\bottomrule
\end{tabular}
\end{table}

\begin{table}[H]
\centering
\caption{Hyperparameters for the large-scale experiment.}
\label{tab:exp-hparams-large-scale}
\begin{tabular}{lc}
\toprule
Hyperparameter & Value \\
\midrule
Base models & \texttt{Qwen2.5-Math-7B}, \texttt{Qwen3-8B} \\
Training dataset & \texttt{BigMath} \citep{bigmath} \\
Rollout group size $N$ & $8$ \\
Reward temperature $\beta$ & $0.1$ \\
Learning rate & $5e-6$ \\
Batch size & $256$ \\
Number of epochs & $1$ \\
\bottomrule
\end{tabular}
\end{table}

\begin{table}[H]
\centering
\caption{Training and evaluation settings for Search-R1 experiments.}
\label{tab:exp-hparams-search-r1}
\begin{tabular}{lc}
\toprule
Setting & Value \\
\midrule
Base model & \texttt{Qwen2.5-3B-Instruct} \\
Training dataset & $25600$ NQ and $25600$ HotpotQA \\
Rollout group size $N$ & $5$ \\
Retriever & E5-base-v2 \\
Max search turns & $4$ \\
Reward temperature $\beta$ & $0.1$ \\
Learning rate & $10^{-6}$ \\
Batch size & $512$ \\
Number of epochs & $1$ \\
\bottomrule
\end{tabular}
\end{table}

\end{document}